\documentclass[11pt]{amsart}

\usepackage[utf8]{inputenc}
\usepackage[T1]{fontenc}
\usepackage{amsmath,amssymb,amsthm,mathtools}
\usepackage{xcolor}
\usepackage[margin=1in]{geometry}
\usepackage{graphicx}
\usepackage{tikz}
\usepackage{booktabs}
\usepackage{enumitem}
\usepackage{xurl}
\usepackage{hyperref}
\usepackage[final,protrusion=true,expansion=false]{microtype}

\graphicspath{{./}}

\hypersetup{colorlinks=true,linkcolor=blue!50!black,
            citecolor=blue!50!black,urlcolor=blue!50!black}

\theoremstyle{plain}
\newtheorem{theorem}{Theorem}[section]
\newtheorem{proposition}[theorem]{Proposition}
\newtheorem{lemma}[theorem]{Lemma}
\newtheorem{corollary}[theorem]{Corollary}

\theoremstyle{definition}
\newtheorem{definition}[theorem]{Definition}

\theoremstyle{remark}
\newtheorem{remark}[theorem]{Remark}
\newtheorem{numcheck}[theorem]{Numerical check}

\newcommand{\R}{\mathbb{R}}
\newcommand{\HH}{\mathbb{H}}
\newcommand{\Sphere}{\mathbb{S}}
\newcommand{\Gr}{\mathrm{Gr}}
\newcommand{\Grt}{\widetilde{\mathrm{Gr}}}
\newcommand{\Graff}{\mathrm{Graff}}

\newcommand{\rank}{\mathrm{rank}}
\newcommand{\dhat}{\hat{d}}
\newcommand{\tip}{\xi}            
\newcommand{\vperp}{v_{\perp}}
\newcommand{\sL}{\sigma_{L}}
\newcommand{\st}{\sigma_{t}}
\newcommand{\se}{\sigma_{e}}
\newcommand{\code}[1]{\texttt{#1}}
\newcommand{\mm}{\,\mathrm{mm}}
\newcommand{\ms}{\,\mathrm{ms}}
\newcommand{\s}{\,\mathrm{s}}
\newcommand{\dg}{^{\circ}}
\newcommand{\T}{^{\mathsf{T}}}
\newcommand{\regime}[1]{\code{#1}}

\title[Grassmannian splatting 2: needle tracking]{%
  Grassmannian Splatting 2:\\
  A Needle Tracker Based on $\Gr(2,4)$ Geometric Rendering}

\author{S.~Dave}
\address{University of Vienna}
\email{shantanu.dave@univie.ac.at}
\author{A.~M.~Berman}

\date{}

\begin{document}

\begin{abstract}
Tracking a needle in two-dimensional B-mode ultrasound is a three-dimensional
problem posed on a two-dimensional measurement. The image is a thin slice of
the tissue, and a detector that works in the image loses the tip of the needle
once it leaves that slice. We present a tracker whose state is the
three-dimensional pose and velocity of the needle and whose model is purely
geometric. A straight shaft moving at constant velocity sweeps out an affine
$2$-plane in spacetime, and is therefore exactly one primitive of $\Gr(2,4)$
Gaussian splatting; its insertion speed is the off-diagonal entry of the
covariance on that plane. The expected frame is obtained from the primitive in
closed form by two Schur complements, the first on time and the second on the
imaging plane. The second is singular for a shaft lying in the plane; it is
made well posed by two measured lengths, the radius of the needle and the
elevational width of the beam, and it yields a visibility scalar that predicts
the brightness of a shaft as it leaves the plane. The needle is tracked by
fitting this rendering to each frame, and no component of the model is
trained. The consequences of its assumptions are derived: the pose is
determined up to reflection across the imaging plane, and the velocity is
determined by the motion across frames. On B-mode frames from an independent
three-dimensional full-wave simulation ($k$-Wave; six insertion regimes, three
seeds) the predicted visibility follows the measured brightness of the shaft.
Where the tip leaves the slice, and when the needle is lost from view, the
tracker has a lower tip error than a 2-D line detector, and it recovers the
insertion speed to within about ten per cent. When the needle stays in the
imaging plane the detector is slightly more accurate, and at steep insertion
the tracker fails, by a mechanism that we identify and remove. No real data
are used; the evaluation is on simulated frames only.
\end{abstract}

\maketitle

\section{Introduction}\label{sec:intro}

A B-mode ultrasound image is a slice of the anatomy.
The transducer insonifies a thin sheet of tissue, about half a millimetre thick,
and displays the echoes returned from that sheet as a two-dimensional image. A
needle guided under ultrasound is a straight rod inserted through that sheet,
and it is seen only where it meets the sheet. The quantities the operator
needs, namely the location of the tip, whether it remains in the plane, and
the direction in which it is leaving, are three-dimensional.

Methods that localise the needle from the B-mode image
\cite{beigi2021,mwikirize2018,mwikirize2021} report a position in the image:
the bright line of the shaft, its visible end, or the tip. The elevational
coordinate is not part of their output, and it is obtained today with
additional hardware, such as a sensor in the needle or an electromagnetic
tracker \cite{xia2017}. When the tip leaves the sheet, a method that works in
the image reports the end of the visible streak, which is not the tip, and
when the shaft is not seen it has nothing to report. In this sense needle
tracking in 2-D ultrasound is not a solved problem: the difficulty is not the
detection of a bright line but the recovery of a moving three-dimensional
object from a sequence of slices of it.

\smallskip
\noindent\textbf{Problem.} Given B-mode frames $I_1,\dots,I_T$ acquired at
times $t_1<\dots<t_T$ by a transducer with imaging plane $\Pi$, estimate at
each time the position $\tip(t_i)\in\R^3$ of the tip of the needle, the
direction of its shaft and its velocity, including at the times at which the
tip lies outside the imaged sheet.
\smallskip

We address this problem with an explicit geometric model and no trained
component. Over a short window a needle shaft is a straight line moving at
constant velocity, and such a line sweeps out an affine $2$-plane in spacetime
$\R^4=\R_t\times\R^3$. The set of such planes is the affine Grassmannian
$\Graff(2,4)$. A spacetime Gaussian splatting pipeline
\cite{grassmann_part1,gr24model} represents dynamic scenes by degenerate
Gaussians supported on exactly these planes, charted by a pair of unit
imaginary quaternions $(p,q)\in\Sphere^2\times\Sphere^2$. The primitive is a
poor model for general video, whose objects deform, but a straight needle
advancing at constant speed is exactly the object it describes. We do three
things.
\begin{itemize}[leftmargin=2em]
\item We take one such primitive as the state $\theta$ of the needle:
  direction, velocity, tip and echo amplitude.
\item We derive the rendering map $(\theta,t)\mapsto I(\theta,t)$ to the
  expected B-mode frame in closed form, by conditioning the primitive first on
  the time $t$ and then on the imaging plane $\Pi$.
\item We estimate $\theta$ at each frame as the maximum a posteriori fit of
  $I(\theta,t_i)$ to the observed frame $I_i$ under a speckle likelihood, with
  a constant-velocity prediction between frames.
\end{itemize}
The tracker is evaluated against a 2-D line detector on frames from a
three-dimensional full-wave acoustic simulation that is independent of the
rendering map. It has the lower tip error where the tip leaves the sheet,
including through a loss of the needle from view for $1.55\s$, and the higher
where the needle stays in the plane; it fails at steep insertion, for a reason
that is isolated in \S\ref{sec:steep}.

\subsection{Contributions}

The contribution is a needle tracker based on the $\Gr(2,4)$ geometric
rendering. Its components are the following.

\begin{enumerate}[leftmargin=2em]
\item \textbf{Model class} (\S\ref{sec:model}). A needle inserted along its own axis
  is exactly one $\Gr(2,4)$ primitive (Proposition~\ref{prop:slice}). The axial
  insertion speed, which accounts for nearly all of a needle's motion and is the
  principal quantity a needle tracker must produce, is not a coordinate of the
  plane. It is encoded in the Gaussian primitive, as the off-diagonal entry
  $s_{ab}$ of the covariance on the plane, and the chart
  $(\sL,\st,a)$ of Proposition~\ref{prop:chart} exposes it.
\item \textbf{The imaging plane is a second Schur complement}
  (\S\ref{sec:plane}), and on the raw primitive it is singular whenever the shaft
  lies in the plane. The remedy is a lift by the
  needle's radius and the beam's elevational width, both of which are measured
  quantities rather than learned ones. After the lift, the rendered brightness is
  the likelihood that the plane cuts the primitive, normalised to its in-plane
  value (Definition~\ref{def:vis}).
\item \textbf{Assumptions implicit in the model} (\S\ref{sec:limits}). The state
  space and the rendering map carry assumptions, and several properties of the
  tracker's output follow from them and not from the data. A constant velocity
  and a fixed plane give at most one crossing of the plane
  (\S\ref{sec:crossing}). The rendering map does not discriminate
  between the two sides of the plane, so the elevational pose is estimated
  modulo reflection and the in-plane configuration is a critical point
  of the likelihood (Proposition~\ref{thm:reflection},
  Corollary~\ref{cor:critical}). A frame rendered at its anchor time does not
  depend on the velocity, which is determined only by the displacement between
  frames (\S\ref{sec:motion}). With a free gain the distance
  from the plane is unidentifiable for a shaft parallel to it
  (Proposition~\ref{prop:ampdegeneracy}). Extrapolating the tip past the
  crossing divides the elevational estimate by $\sin\varepsilon$, $\varepsilon$ the
  azimuth (Remark~\ref{rem:lever}).
\item \textbf{The tracker} (\S\ref{sec:tracker}). A warm-started per-frame
  MAP estimate of the needle state under the rendering map, with a RANSAC
  bootstrap, a constant-velocity prediction whose velocity is estimated from
  the sequence of tips, and a fusion with the endpoint of a
  2-D detector. Both the velocity update and the fusion are gated by the
  model's own predicted tip visibility.
\item \textbf{Evaluation on full-wave simulated B-mode} (\S\ref{sec:kwave}). A
  three-dimensional $k$-Wave simulation \cite{treeby2010} of a steel cylinder
  under a lens-focused linear array, with none of the tracker's assumptions
  built in, reproduces the visibility law and the specular law. On its frames
  the tracker has a lower tip error than a 2-D detector in the regimes where the
  tip leaves the slab and recovers the insertion speed, and it fails in one
  regime, for a reason we isolate to a single state coordinate.
  Section~\ref{sec:summary} lists the strengths and the weaknesses that the
  evaluation shows.
\end{enumerate}

\subsection{Scope}

There is no real data in this paper. The tracker is evaluated on B-mode frames
produced by the $k$-Wave simulation (\S\ref{sec:kwave}), which is independent of
the tracker's forward model, at three seeds and one scanner configuration. The
statements of \S\ref{sec:plane}--\S\ref{sec:limits} are derivations about the
forward model. The implementation was also run on frames generated by its own
forward model. Those runs verify the implementation and the optimiser; they are
documented in the repository and are not offered as evidence of accuracy. The limits of the
evaluation are stated in \S\ref{sec:summary}.

\subsection{Relation to prior work}

\emph{Localisation in the image.} Needle localisation from B-mode images has a
substantial literature; the review \cite{beigi2021} divides it into signal and
image processing, modifications of the needle and of the insertion, changes to
image formation, motion-based analysis and machine learning, and names the
reliance on the visibility of the needle in the static image as the main
limitation of most methods. Learned detectors locate the shaft and the tip in
single frames \cite{mwikirize2018}, and from the motion between consecutive
frames when the shaft is not visible \cite{mwikirize2021}; the latter reports a
tip error of about $0.5\mm$ on ex vivo tissue. The output of these methods is a
position $(x,y)$ in the image. The present work does not compete with them; it
is a geometric layer on top of a detector (\S\ref{sec:fusion}). The detector
supplies what it measures well, the axial coordinate, and the model supplies
what a method working in the image does not, the pose of the line in three
dimensions and its distance from the plane. The detector used in this paper is
a RANSAC line detector and not a learned one. A learned tip detector would
probably narrow or reverse the difference found in \S\ref{sec:kwaveresults}
for a needle that stays in the plane; it would not change the comparison where
the tip is outside the imaged sheet.

\emph{Two meanings of ``out of plane''.} In the clinical and the learning
literature an \emph{out-of-plane} needle is usually one inserted across the
imaging plane, so that it appears in the image as a dot, and out-of-plane
localisation means finding that dot in the image
\cite{chin2008,mwikirize2021}. In this paper the term refers to the elevational
coordinate: a tip is out of plane when it lies outside the imaged sheet, and
the quantity estimated is its distance from the plane.

\emph{Hardware.} The three-dimensional position of the tip, including outside
the imaging plane, is measured by systems that add equipment: electromagnetic
or optical tracking of the needle and the probe, a sensor at the tip of the
needle, or three-dimensional ultrasound; \cite{xia2017} is an example with a
fibre-optic hydrophone in the needle. These solve the problem by a further
measurement. The present work uses the frames of an ordinary 2-D probe and
nothing else.

\emph{The primitive.} The companion model paper \cite{gr24model} sets up the primitive
and proves the time-slice formulas from which we start; the companion note
\cite{graff24} develops the global geometry of the primitive's parameter space.
Here we use only the time slice.

\subsection{Conventions and reproducibility}

Transducer coordinates are in millimetres: $x$ lateral, $y$ depth along the
beam, $z$ elevational. The imaging plane is $\Pi=\{z=0\}$ with unit normal
$n=e_z$. The \emph{azimuth} $\varepsilon$ of a line is the angle between the line
and $\Pi$; the \emph{inclination} is the angle between the line and the
horizontal within the plane, the clinical insertion angle. Transducer
coordinates are taken to be an inertial frame over the tracking window: the
transducer is held fixed, or translates at constant velocity, in which case all
velocities below are relative to the transducer and the imaging plane $\Pi$ is
fixed in these coordinates. A rotation of the transducer during the window is
outside the model class (\S\ref{sec:crossing}). The script and the result file behind every table, figure and numerical
statement are listed in Table~\ref{tab:repro}; the test suite of the repository
asserts the identities of \S\ref{sec:model}--\S\ref{sec:limits} that admit a
unit test.
The repository is
\url{https://github.com/Zentrum-fur-nachhaltige-Algorithmik/NeedleTracking}; the
\code{grassmann-gr24} pipeline on which it depends is
\url{https://github.com/Zentrum-fur-nachhaltige-Algorithmik/gr24-pipeline}.

\section{The model class}\label{sec:model}

\subsection{The primitive}

A primitive of the \code{grassmann-gr24} pipeline is a Gaussian on $\R^4$ with
covariance of rank $2$, supported on an affine plane $\mu+E$, where $E$ is a
linear $2$-plane and $\mu\in\R^4$ a free anchor. Using the quaternionic structure $\R^4\cong\HH$, any pair
$(p,q)\in\Sphere^2\times\Sphere^2$ of unit imaginary quaternions encodes a
linear $2$-plane $E_{p,q}=\{z\in\HH: pz=zq\}$, and conversely any oriented
$2$-plane $E$ determines a pair of unit vectors $(p,q)$ with $E=E_{p,q}$. This
is the classical diffeomorphism $\Grt(2,4)\cong\Sphere^2\times\Sphere^2$ of the
oriented Grassmannian. Since the planes are to represent lines moving in time,
those planes on which time is constant are excluded; they correspond to the
antidiagonal $p=-q$, which is removed from the chart. The covariance is a
$2\times2$ symmetric positive definite matrix $\Sigma_k$ in an orthonormal basis
$(e_1,e_2)$ of $E$; the basis used in this paper is fixed in \eqref{eq:basis}. The primitive therefore has $4+4+3=11$ geometric degrees of
freedom \cite{graff24}.

\begin{figure}[t]
\centering
\begin{tikzpicture}[>=stealth, line cap=round]
  \begin{scope}[x={(1.55cm,-0.28cm)}, y={(0.50cm,1.15cm)}]
    \fill[black!5] (-2.3,-1.7) -- (2.9,-1.7) -- (2.9,1.9) -- (-2.3,1.9) -- cycle;
    \draw[black!45] (-2.3,-1.7) -- (2.9,-1.7) -- (2.9,1.9) -- (-2.3,1.9) -- cycle;
    \node[black!60, anchor=south west] at (-2.3,1.9) {$\mu+E$};
    \fill[black!18] plot[domain=0:360, samples=90, smooth cycle]
      ({2.0*cos(\x)}, {0.62*sin(\x)+0.9*cos(\x)});
    \draw[thin] (0,-1.7) -- (0,1.9);
    \draw[thin] (1.25,-1.7) -- (1.25,1.9);
    \node[anchor=north] at (0,-1.7) {$t=t_a$};
    \node[anchor=north] at (1.25,-1.7) {$t=t_0$};
    \draw[line width=2.2pt] (0,-0.62) -- (0,0.62);
    \draw[line width=2.2pt] (1.25,-0.0575) -- (1.25,1.1825);
    \fill (0,0) circle (1.6pt) node[anchor=east, xshift=-2pt] {$\mu$};
    \fill (1.25,0.5625) circle (1.6pt);
    \draw[->, thick] (0,0) -- (1.25,0.5625);
    \node[anchor=west] at (1.32,0.56) {$m(t_0)$};
    \draw[->] (-2.3,-1.7) -- (-2.3,-0.7) node[anchor=east] {$(0,\dhat)$};
    \draw[->] (-2.3,-1.7) -- (-1.3,-1.7) node[anchor=north, yshift=-1pt] {$(1,\vperp)$};
  \end{scope}
  \draw[->] (-3.9,-3.05) -- (4.9,-3.05) node[anchor=west] {$t$};
\end{tikzpicture}
\caption{The primitive as a moving segment. The Gaussian is supported on the
affine plane $\mu+E\subset\R^4$, and its covariance is indicated by the shaded
ellipse. Each time slice of the plane is a line in $\R^3$ with direction
$\dhat$. On the slice at time $t_0$ the covariance selects a segment (bold) of
the same length as at the anchor time $t_a$, centred at a point $m(t_0)$ that
moves at constant velocity (arrow). The component of this velocity along
$\dhat$ is the shear of the ellipse, and the transverse component $\vperp$ is
the tilt of the plane against the time axis; both are made precise in
Lemma~\ref{lem:gauge} and Proposition~\ref{prop:slice}.}
\label{fig:slice}
\end{figure}
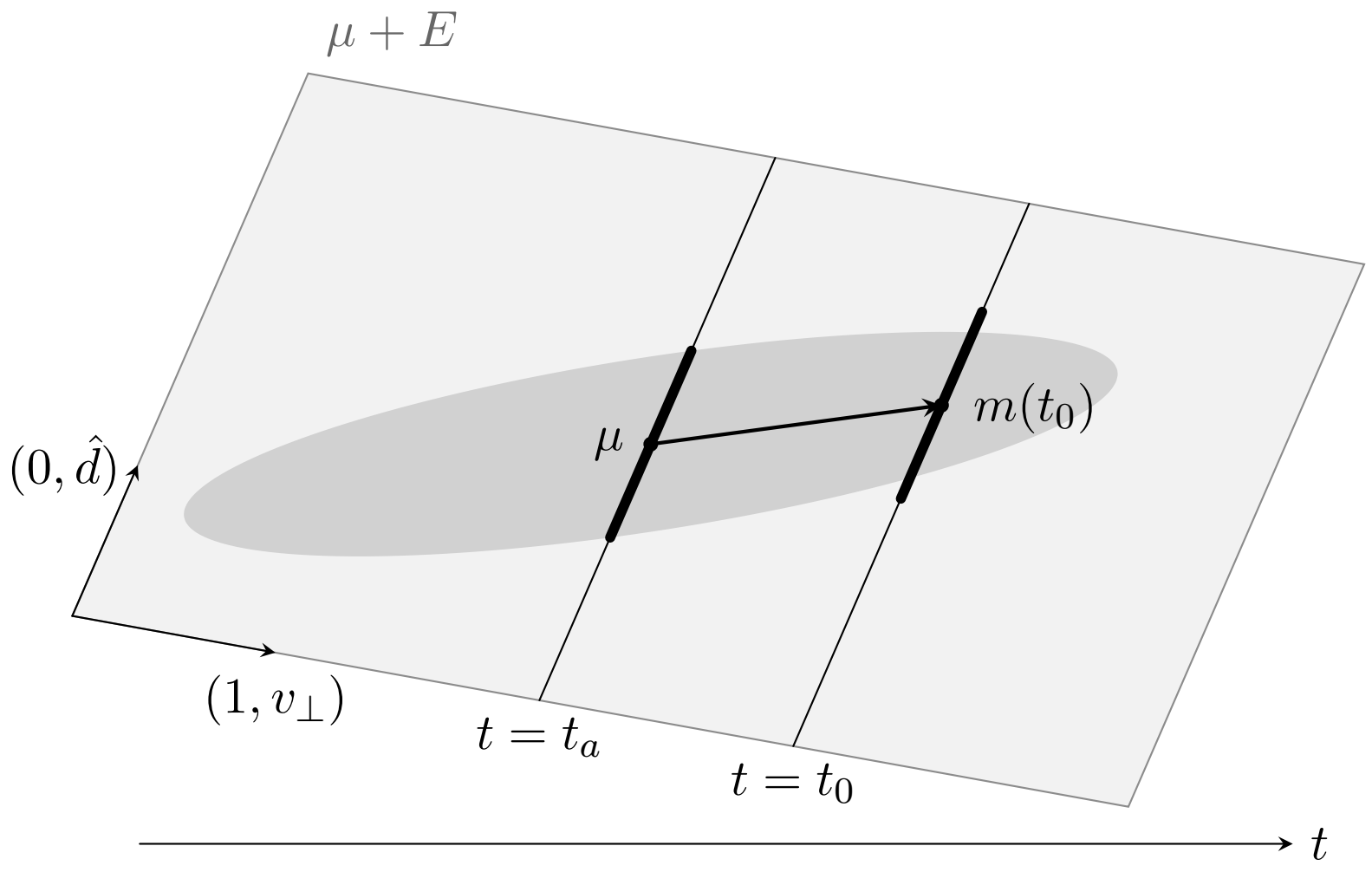

The model therefore consists of Gaussians supported on affine planes $\mu+E$.
The slice of such a plane at a fixed time $t=t_0$ is a line in $\R^3$. The
covariance determines which segment of this line carries the mass at time $t_0$
and, as $t_0$ varies, how this segment translates at constant velocity. This is
the reason the primitive is a candidate model for a needle
(Figure~\ref{fig:slice}).

\subsection{A needle as a primitive}

\begin{definition}[needle state]\label{def:state}
A needle state is $\theta=(\dhat,\vperp,a,\tip,A)$ with $\dhat\in\Sphere^2$ the
shaft direction (pointing from the entry towards the tip), $\vperp\in\R^3$ with
$\vperp\perp\dhat$ the transverse velocity, $a\in\R$ the axial insertion speed,
$\tip\in\R^3$ the tip at the anchor time $t_a$, and $A>0$ the echo amplitude.
Fixed physical constants are the exposed length $L$, the shaft radius $r$ and the
presence window $\st$. The tip at time $t$ is $\tip(t)=\tip+(t-t_a)\,w$ with
$w=a\dhat+\vperp$, and the shaft is $\{\tip(t)+s\dhat: s\in[-L,0]\}$.
\end{definition}

The packed state has $3+3+1+3+1=11$ numbers, which coincides with the
primitive's $11$ in count but not in content: $\dhat$ carries a norm gauge, and
$A$ is not a geometric coordinate.

The world-sheet of the shaft is
\[
  W=\{(t,\;\tip+(t-t_a)w+s\dhat)\}\subset\R^4,
\]
which lies in the affine plane through $(t_a,\tip)$ spanned by $(0,\dhat)$ and
$(1,w)$.

The point of $\Gr(2,4)$ that this plane defines is described in the chart
$(p,q)$ by the direction $\dhat$ and the transverse velocity $\vperp$. The plane
spanned by $(0,\dhat)$ and $(1,\vperp)$ is $E_{p,q}$ with
\[
  \lambda=\frac{1}{\sqrt{1+|\vperp|^2}},\qquad
  p_{\mathrm{im}}=\lambda(\dhat-\dhat\times\vperp),\qquad
  q_{\mathrm{im}}=\lambda(\dhat+\dhat\times\vperp),
\]
which is the library's chart map $(\dhat,\vperp)\mapsto(p,q)$, the velocity
chart of \cite{gr24model}. Its inverse is
$c=p\cdot q=(1-|\vperp|^2)/(1+|\vperp|^2)$ and $\vperp=-(p\times q)/(1+c)$. The
excluded antidiagonal $c=-1$ corresponds to $|\vperp|=\infty$, infinite
transverse drift, far outside the transverse drift of a needle, which is of the
order of millimetres per second.

The axial speed $a$ does not appear in these formulas: it is not encoded in the
point of the Grassmannian.

\begin{lemma}\label{lem:gauge}
The plane spanned by $(0,\dhat)$ and $(1,w)$ depends on $w$ only through
$\vperp=w-(w\cdot\dhat)\dhat$. In particular the axial speed $a=w\cdot\dhat$ is
not a coordinate of the point of $\Gr(2,4)$.
\end{lemma}

\begin{proof}
$(1,w)=(1,\vperp)+a(0,\dhat)$, so $\mathrm{span}\{(0,\dhat),(1,w)\}=
\mathrm{span}\{(0,\dhat),(1,\vperp)\}$.
\end{proof}

This is the statement that a line is invariant under sliding along itself. The
direction part of the primitive, a point of a $4$-manifold, is exactly
$(\dhat,\vperp)$: two for the direction, two for the transverse velocity.

The insertion speed is encoded in the covariance. To exhibit it we fix a basis
of the plane adapted to the time splitting $\R^4=\R e_0\oplus\R^3$, where
$e_0=(1,0)$ is the time direction. Since $E$ is not time-constant, the
intersection $E\cap e_0^{\perp}$ is a line, spanned by the unit vector
$e_1=(0,\dhat)$, and the second basis vector is then determined by
orthonormality:
\begin{equation}\label{eq:basis}
  e_1=(0,\dhat),\qquad e_2=\lambda(1,\vperp),\qquad
  \Sigma_k=\begin{pmatrix} s_{aa}& s_{ab}\\ s_{ab}& s_{bb}\end{pmatrix},
\end{equation}
where $\Sigma_k$ denotes the covariance expressed in this basis. The symmetric
$2$-tensor $\Sigma=\sum_{ij}(\Sigma_k)_{ij}e_ie_j\T$ on $\R^4$ does not depend on
the choice of basis in $E$, but the individual entries $s_{aa},s_{ab},s_{bb}$,
and the chart below, do. The adapted basis is determined by $e_0$ up to the signs
of $e_1$ and $e_2$; reversing $e_1$ reverses $\dhat$ and the sign of $s_{ab}$
together, which is the gauge of Lemma~\ref{lem:gauge}, and reversing $e_2$ is
excluded by the orientation of time.

\begin{proposition}[the $(\sL,\st,a)$ chart]\label{prop:chart}
Fix $\lambda>0$. The map
\[
  (\sL,\st,a)\longmapsto\Sigma_k=
  \begin{pmatrix}\sL^2+a^2\st^2 & a\st^2/\lambda\\ a\st^2/\lambda & \st^2/\lambda^2\end{pmatrix}
\]
is a bijection from $\{\sL>0,\st>0,a\in\R\}$ onto the symmetric positive
definite $2\times2$ matrices, with inverse $\st^2=\lambda^2s_{bb}$,
$a=s_{ab}/(\lambda s_{bb})$, $\sL^2=s_{aa}-s_{ab}^2/s_{bb}$.
\end{proposition}

\begin{proof}
The matrix in the statement factors as $\Sigma_k=LDL\T$ with
\[
  L=\begin{pmatrix}1 & a\lambda\\ 0 & 1\end{pmatrix},\qquad
  D=\mathrm{diag}\bigl(\sL^2,\;\st^2/\lambda^2\bigr).
\]
Every symmetric positive definite $2\times2$ matrix has a unique factorisation
of this form with $L$ unit upper triangular and $D$ diagonal with positive
entries, namely $D_{22}=s_{bb}$, $L_{12}=s_{ab}/s_{bb}$ and
$D_{11}=s_{aa}-s_{ab}^2/s_{bb}$, and conversely a symmetric matrix with such a
factorisation is positive definite. Reading off $a\lambda=L_{12}$,
$\st^2/\lambda^2=D_{22}$ and $\sL^2=D_{11}$ gives the inverse formulas.
\end{proof}

The three parameters acquire their meaning from the time slice.

\begin{proposition}[the time slice]\label{prop:slice}
Let $X\sim\mathcal N(\mu,\Sigma)$ on $\R^4$ with $\mu=(t_a,\tip)$ and
$\Sigma=\sum_{ij}(\Sigma_k)_{ij}e_ie_j\T$ in the adapted basis, and let
$(\sL,\st,a)$ be the chart coordinates of $\Sigma_k$. Conditioning on $t=t_0$
gives a Gaussian on $\R^3$ with
\[
  \Sigma_{3D}(t_0)=\sL^2\,\dhat\dhat\T,\qquad
  m(t_0)=\tip+(t_0-t_a)\,(a\dhat+\vperp),
\]
and the marginal variance of the time coordinate is $\Sigma_{tt}=\st^2$.
In particular $\rank\Sigma_{3D}(t_0)=1$ for every $t_0$, and the slice is the
needle of Definition~\ref{def:state} with axial speed $a=s_{ab}/(\lambda s_{bb})$,
along-shaft standard deviation $\sL$ and presence window $\st$.
\end{proposition}

\begin{proof}
A point of the support is $\mu+\alpha e_1+\beta e_2=(t_a+\lambda\beta,\;
\tip+\alpha\dhat+\lambda\beta\vperp)$ with $(\alpha,\beta)\sim\mathcal N(0,\Sigma_k)$.
Let $\gamma=\alpha-(s_{ab}/s_{bb})\beta$ be the residual of the regression of
$\alpha$ on $\beta$. Its covariance with $\beta$ is
$s_{ab}-(s_{ab}/s_{bb})s_{bb}=0$, so $\gamma$ and $\beta$ are uncorrelated and,
being jointly Gaussian, independent; its variance is the Schur complement
$s_{aa}-s_{ab}^2/s_{bb}=\sL^2$; and $s_{ab}/s_{bb}=a\lambda$ by
Proposition~\ref{prop:chart}. Hence $\alpha=a\lambda\beta+\gamma$ with
$\gamma\sim\mathcal N(0,\sL^2)$ independent of $\beta$, which is the
factorisation $\Sigma_k=LDL\T$ written out. The constraint $t=t_0$ fixes $\beta=\beta_0=(t_0-t_a)/\lambda$, so the
conditional law of $\alpha$ is $\mathcal N(a(t_0-t_a),\sL^2)$. Substituting,
$x=\tip+\alpha\dhat+(t_0-t_a)\vperp$ has mean $\tip+(t_0-t_a)(a\dhat+\vperp)$
and covariance $\sL^2\dhat\dhat\T$. The time marginal is
$\mathrm{Var}(\lambda\beta)=\lambda^2\,\st^2/\lambda^2=\st^2$.
\end{proof}

The rank-one statement is the rank-1 collapse theorem of the model paper
\cite{gr24model}, which also proves the explicit form above in the velocity
chart, and it is the one theorem of the model class on which the rest of the
paper depends. The location of the axial speed deserves emphasis. The natural
count of a needle state from the primitive, direction, transverse velocity,
anchor and length, has no slot for the insertion speed, which is nearly all of
the motion. Proposition~\ref{prop:slice} identifies that slot as the off-diagonal entry of
$\Sigma_k$. A tracker may therefore carry a length, a time and a speed in place
of three covariance entries, with no loss of expressiveness. The bijection of
Proposition~\ref{prop:chart} is asserted in \code{test\_chart\_is\_a\_bijection}.

\begin{remark}[two evaluations of the time slice]\label{rem:direct}
The time slice can be evaluated through the library's chart, by the path
\code{dv\_to\_pq} $\to$ \code{compute\_derived} $\to$ \code{condition\_on\_time},
or directly from the formula of Proposition~\ref{prop:slice}. The two agree on
the covariance to better than $10^{-10}$ over $300$ random states at the anchor
time, and exactly on the mean and the amplitude
(\code{test\_direct\_slice\_\allowbreak matches\_the\_library\_at\_the\_anchor}).
The tracker can therefore be implemented from Proposition~\ref{prop:slice}
alone. That form is the better conditioned, since it never forms
$s_{aa}-s_{ab}^2/s_{bb}$ and so avoids the cancellation, of relative size
$1+(a\st/\sL)^2$, in recovering $\sL^2$ from the covariance on the plane.
\end{remark}

\section{The imaging plane as a second Schur complement}\label{sec:plane}

Four distinct objects are called models in what follows, and we fix their names
here. The \emph{model class} is the geometric object of \S\ref{sec:model}, the
$\Gr(2,4)$ primitive. The \emph{forward model} is the renderer: the map
$(\theta,t)\mapsto I(\theta,t)$ from a needle state and a time to an expected
B-mode frame, specified step by step in \S\ref{sec:pipeline} below. Two
simulators generate the synthetic data of this paper. The first, used for the
numerical checks of \S\ref{sec:limits} and as a reference in \S\ref{sec:kwave}, is
the forward model itself with tissue clutter and speckle added. The second, used
for the evaluation of \S\ref{sec:kwave}, is the acoustic solver $k$-Wave,
which shares nothing with the forward model.

Proposition~\ref{prop:slice} turns the primitive at time $t_0$ into a Gaussian
$\mathcal N(m,\Sigma_{3D})$ on $\R^3$. An imaging plane $\Pi=\{x: n\cdot x=c\}$
with unit normal $n$ is a second linear constraint, and conditioning on it is a
second Schur complement. Let $e=n\cdot m-c$ denote the signed elevational offset
of the mean from $\Pi$ and $D=n\T\Sigma n$ the variance of the offset $n\cdot X$.
Provided $D>0$, the conditional law on $\Pi$ has mean $m-\Sigma n\,e/D$ and covariance
$\Sigma-\Sigma nn\T\Sigma/D$, and the marginal density of $n\cdot X$ at the
value $c$ is
\[
  \frac{1}{\sqrt{2\pi D}}\exp\!\Bigl(-\frac{e^2}{2D}\Bigr).
\]
In transducer coordinates (\S\ref{sec:intro}) the plane is $\{z=0\}$, so $c=0$,
$n=e_z$ and $e=n\cdot m$; this normalisation is used from now on. The formulas
of this section are applied frame by frame and would hold unchanged for a plane
that varies with the frame. The standing assumption that $\Pi$ is the same for
all $t$ is used only in \S\ref{sec:limits}.

For the raw slice $\Sigma=\Sigma_{3D}(t_0)=\sL^2\dhat\dhat\T$ the conditioning
variance is
\[
  D=\sL^2\,(n\cdot\dhat)^2 ,
\]
which vanishes exactly when the shaft is parallel to the imaging plane. In that
configuration the conditional law is undefined and the offset density is a delta
function at $e=0$. The configuration in which the conditioning fails is
therefore the one in which a needle tracker operates most of the time, and the
one in which the needle is most visible: a shaft in the plane has visibility
$1$, and a shaft $0.5\mm$ away from it has visibility $0$. A direct use of the
raw primitive presupposes that it supports this operation. It does not, and
this is the most consequential structural fact in the study, since it makes a
lift necessary.

\begin{definition}[the lift]\label{def:lift}
We define the \emph{lifted covariance} of the slice as
\[
  \Sigma_{\mathrm{lift}}=\Sigma_{3D}+r^2\bigl(I-\dhat\dhat\T\bigr)+\se^2\,nn\T .
\]
The second term is the \emph{object lift}: the shaft radius $r$ is added
transverse to the shaft, which turns the rank-one needle into a cylinder. The
third term is the \emph{sensor term}: the elevational beam, of half-width $\se$,
blurs the object along $n$, so that the imaged point is $X+\epsilon$ with
$\epsilon\sim\mathcal N(0,\se^2nn\T)$ independent of $X$. The conditioning of
$\Sigma_{\mathrm{lift}}$ on $\Pi$ by the formulas above has conditioning
variance
\[
  D=n\T\Sigma_{\mathrm{lift}}\,n
   =\sL^2(n\cdot\dhat)^2+r^2\bigl(1-(n\cdot\dhat)^2\bigr)+\se^2 .
\]
The first two terms are a convex combination of $\sL^2$ and $r^2$, so
$D\ge\min(\sL^2,r^2)+\se^2>0$ for every shaft direction and every plane.
\end{definition}

The two terms act differently. The sensor term is supported on $n$, so it
leaves the in-plane marginal $P\Sigma_{\mathrm{lift}}P$, $P=I-nn\T$, unchanged
and enters the in-plane conditional mean and covariance only through $D$; the
object lift changes the in-plane footprint itself. Both are measured quantities ($r=0.35\mm$ for a 22G
needle, $0.64\mm$ for 18G, $\se\approx0.6\mm$ for a linear array). This is a
favourable difference from the video setting \cite{grassmann_part1}, where the
corresponding lift was a free parameter that the optimiser inflated to a blur of
seven pixels; here it is fixed by the needle gauge.

\begin{definition}[visibility]\label{def:vis}
The \emph{visibility scalar} of a shaft point with elevational offset $e$ is
$V=\exp(-e^2/2D)$ with $D$ as in Definition~\ref{def:lift}. The forward model
renders a shaft point with peak brightness
\[
  I_{\mathrm{peak}}=A\cdot S(\psi)\cdot V,\qquad
  S(\psi)=\exp\!\Bigl(-\frac{\cos^2\psi}{2\kappa^2}\Bigr),
\]
where $\psi$ is the angle between the shaft and the beam direction and
$S$ is the specular angular response.
\end{definition}

The angular factor $S$ is our model of the steep-angle dropout: a shaft is a
specular reflector, and its return depends on the angle between the shaft and
the beam, a quantity the primitive carries explicitly. The Gaussian form in
$\cos\psi$ with a single width $\kappa$ is a modelling choice of the present
paper. The value $\kappa=0.5$ places the half-response
near $36\dg$ of inclination. For an unsteered linear probe and a needle without
echogenic treatment, the review \cite{chin2008} reports that the in-plane visibility of the shaft
improves as the needle approaches the perpendicular to the beam, that is, at
shallow inclinations; the full-wave simulation of \S\ref{sec:kwave} measures
the ratio of the $52\dg$ to the $20\dg$ brightness at $0.23$--$0.47$, against
$0.35$ for this law.

The visibility scalar is the normalised likelihood of the plane constraint.
Let
\[
  p_e=(2\pi D)^{-1/2}\exp\bigl(-e^2/2D\bigr)
\]
be the marginal density of the offset $n\cdot X$ of the lifted primitive,
evaluated at the imaging plane, for a shaft point whose mean lies at offset
$e$. Since $D$ does not depend on $e$, the
supremum of $p_{e'}$ over $e'$ is attained at $e'=0$, and
\[
  V=\frac{p_e}{\sup_{e'}p_{e'}}=\frac{p_e}{p_0},
\]
the likelihood that the imaging plane cuts the lifted primitive, relative to its
value for a shaft point lying in the plane. The forward model renders a shaft
point with peak brightness proportional to this ratio: the in-plane Gaussian of
each sub-primitive is scaled to unit peak rather than unit mass and multiplied
by $A\,S(\psi)\,V$, which discards the factor $(2\pi D)^{-1/2}$, dependent on the
shaft orientation through $D$. This normalisation is the one point at which the
render departs from the probabilistic object. Normalising to unit mass would retain the factor
$(2\pi D)^{-1/2}$ and make a shaft parallel to the plane brighter than an
oblique one by geometry alone, in addition to the specular factor $S$.
Normalising to unit peak treats the shaft as a reflector of constant brightness
whose return is reduced only by the elevational offset, through $V$, and by the
incidence angle, through $S$. We call the resulting statement, that the
brightness of a shaft point is proportional to $V$ with a slope depending only
on gain and angle, the \emph{visibility law}. Within the forward model it holds
by construction. Its content is tested outside the model:
\S\ref{sec:kwave} measures the brightness of a $k$-Wave shaft
against the same scalar, with no renderer in between, and finds
$r=0.69$--$0.99$ over four regimes and three seeds.
That measurement is what justifies calling the visibility law a prediction
rather than a definition.

\subsection{The per-frame pipeline}\label{sec:pipeline}

We now specify the forward model $(\theta,t)\mapsto I(\theta,t)$ completely.
Its inputs are a needle state $\theta$ (Definition~\ref{def:state}), a time $t$,
and the probe constants: the normal $n$, an orthonormal basis $(u_1,u_2)$ of
$\Pi$, the beam direction $b\in\Pi$, the elevational width $\se$, the in-plane
point-spread widths $(\sigma_{\mathrm{lat}},\sigma_{\mathrm{ax}})$, the specular
width $\kappa$, and the pixel grid $\{x_j\}\subset\Pi$. Its output is the
expected B-mode envelope, one value in $[0,1)$ per pixel.

\begin{enumerate}[leftmargin=2em,label=\textit{Step \arabic*.},ref=\arabic*]
\item\label{step:sample} \emph{Sampling the shaft.} The shaft of length $L$ is
  represented by $K$ sub-primitives (we use $K=24$) with centres at the arc
  positions $s_k=-(k+\tfrac12)L/K$, $k=0,\dots,K-1$, measured from the tip. Each
  is a $\Gr(2,4)$ primitive with the direction $(\dhat,\vperp)$ of $\theta$, the
  anchor $(t_a,\tip+s_k\dhat)$, and chart coordinates $(\sL,\st,a)$ in which
  $\st$ and $a$ are those of $\theta$ and $\sL=L/(2K)$, so that adjacent
  sub-primitives overlap at one standard deviation.
\item\label{step:time} \emph{Conditioning on time.} By
  Proposition~\ref{prop:slice}, sub-primitive $k$ at time $t$ is the rank-one
  Gaussian with mean $m_k=\tip+s_k\dhat+(t-t_a)(a\dhat+\vperp)$ and covariance
  $\Sigma_{3D}=\sL^2\dhat\dhat\T$. It carries the weight
  $\omega_k=A\exp\bigl(-(t-t_a)^2/2\st^2\bigr)$, the echo amplitude times the
  presence window. The tracker re-anchors the state at every frame, so it
  evaluates this step at $t=t_a$, where $\omega_k=A$.
\item\label{step:lift} \emph{The lift.} $\Sigma_{3D}$ is replaced by
  $\Sigma_{\mathrm{lift}}$ of Definition~\ref{def:lift}.
\item\label{step:plane} \emph{Conditioning on the plane.} With $e_k=n\cdot m_k$
  and $D=n\T\Sigma_{\mathrm{lift}}n$, the conditional law of sub-primitive $k$
  on $\Pi$ has mean $m_k-\Sigma_{\mathrm{lift}}n\,e_k/D$ and covariance
  $\Sigma_{\mathrm{lift}}-\Sigma_{\mathrm{lift}}nn\T\Sigma_{\mathrm{lift}}/D$.
  Both lie in $\Pi$: the mean satisfies $n\cdot(m_k-\Sigma_{\mathrm{lift}}n\,e_k/D)=0$
  and the covariance annihilates $n$. Their coordinates in the basis
  $(u_1,u_2)$ are denoted $\mu_k\in\R^2$ and $C_k\in\R^{2\times2}$, and the
  visibility is $V_k=\exp(-e_k^2/2D)$.
\item\label{step:psf} \emph{The imaging point-spread function.} The in-plane
  covariance is widened by the resolution cell of the scanner,
  $C_k\leftarrow C_k+\mathrm{diag}(\sigma_{\mathrm{lat}}^2,\sigma_{\mathrm{ax}}^2)$,
  with $\sigma_{\mathrm{lat}}=0.35\mm$ and $\sigma_{\mathrm{ax}}=0.20\mm$.
\item\label{step:amp} \emph{Amplitude.} The peak brightness of sub-primitive
  $k$ is $a_k=\omega_k\,S(\psi)\,V_k$. Here $\omega_k$ is the weight of
  Step~\ref{step:time}, which is the same for all $k$, $S$ is the specular
  response of Definition~\ref{def:vis}, and $\cos\psi=\dhat\cdot b$, where $b$
  is the beam direction, $e_y$ in transducer coordinates.
\item\label{step:splat} \emph{Splatting.} At the pixel $x_j$ the envelope is
  \[
    I(\theta,t)(x_j)=\max_{k}\;a_k\exp\!\Bigl(-\tfrac12\,(x_j-\mu_k)\T C_k^{-1}(x_j-\mu_k)\Bigr).
  \]
  Each Gaussian is normalised to unit peak, and the $K$ sub-primitives are
  combined by a maximum rather than by alpha compositing, because they sample
  one continuous reflector and are not $K$ independent scatterers; compositing
  $K$ overlapping Gaussians would saturate the envelope and obscure the
  amplitude effects under study.
\end{enumerate}

This completes the forward model. The observation model that turns it into a
likelihood is as follows. The simulator composes the needle envelope $I$ with a
static tissue background $B$ by the saturating rule $1-(1-I)(1-B)$ and
multiplies the result by unit-mean Rayleigh speckle, the statistics of fully
developed speckle \cite{wagner1983}. The data term of the tracker is the
corresponding Rayleigh negative log-likelihood of the observed frame, given the
rendered envelope composed with a background estimate, summed over pixels.

Of these steps only Step~\ref{step:time} involves the Grassmannian.
Steps~\ref{step:lift}--\ref{step:splat} and the observation model do not depend
on how the mean and covariance of Step~\ref{step:time} were produced, so the
two evaluations of Remark~\ref{rem:direct} differ in that step only.

\section{Assumptions implicit in the model}\label{sec:limits}

The tracker estimates a state in the state space of
Definition~\ref{def:state} by fitting the rendering map $I$ of
\S\ref{sec:pipeline}. Both are choices, and they carry three assumptions: the
shaft is straight and moves at constant velocity over the tracking window; the
imaging plane $\Pi$ is fixed in transducer coordinates (\S\ref{sec:intro}); and
the image depends on the elevational coordinate only in the way that
Steps~\ref{step:lift}--\ref{step:amp} of $I$ prescribe. This section records
what follows from these assumptions. The statements below are properties of the
model, and therefore of every estimate the tracker produces. They are not
statements about needles or about ultrasound imaging in general, and each
changes if the corresponding assumption is changed. Two of
them are accompanied by a numerical check, and the kind of check is named with
each: a direct evaluation of the forward model of \S\ref{sec:pipeline}, or
end-to-end runs of the tracker of \S\ref{sec:tracker} on frames generated by the forward
model with tissue clutter and speckle (\S\ref{sec:pipeline}). The single crossing of \S\ref{sec:crossing} uses the
affine-in-time structure, which is the defining property of a $2$-plane in
spacetime; Proposition~\ref{thm:reflection} is a symmetry of the rendering map;
the remaining statements are elementary once the coordinates are in place.

\subsection{Constant velocity and a fixed plane: a single crossing}\label{sec:crossing}

Let $\theta$ be a needle state and $z(s,t)=n\cdot(\tip(t)+s\dhat)$ the elevational
offset of the shaft point at arc parameter $s$. By Definition~\ref{def:state},
\[
  z(s,t)=n\cdot\tip+(t-t_a)\,n\cdot w+s\,n\cdot\dhat ,
\]
which is affine in $t$ for each fixed $s$: the world line of a material point is
a straight line in spacetime, and it meets the hyperplane $\R_t\times\Pi$ in one
point, in the whole line, or not at all. Unless $n\cdot w=0$, each material
point of the shaft therefore crosses $\Pi$ exactly once, at
\begin{equation}\label{eq:crossing}
  t^*(s)=t_a-\frac{n\cdot\tip+s\,n\cdot\dhat}{n\cdot w},
\end{equation}
and the shaft meets $\Pi$ during the interval $t^*([-L,0])$ and does not return
to it afterwards. If $n\cdot w=0$ no point crosses at all.

A return to the plane after an excursion, that is, two crossings by one
material point, is therefore outside the model class. It requires $n\cdot w$ to
change sign, which is an acceleration of the needle relative to the transducer. A
uniform translation of the transducer is absorbed in $\vperp$
(\S\ref{sec:intro}); for a hand-held transducer a sign change means a
rotation of the imaging plane by the operator, an exogenous event that no
constant-velocity model forecasts. The single crossing is thus a consequence of
the constant-velocity assumption and of the fixed plane, and not a property of
needles: a real needle can return to the plane, and the model then no longer
describes it. What the model provides is the prediction of the one crossing
towards which the needle is moving, whether an exit or an entry, which is exact
within the model and is not available from a 2-D detector. For a return, the
output of the tracker is that the needle does not return on its present
trajectory, followed by re-acquisition when the shaft reappears.

\subsection{The rendering map and reflection across the plane}\label{sec:reflection}

Let $M=I-2nn\T$ be the reflection across $\Pi$, which is
$\mathrm{diag}(1,1,-1)$ in transducer coordinates, and let it act on states by
$M\theta=(M\dhat,M\vperp,a,M\tip,A)$. The reflection acts on the state only; the
probe constants of \S\ref{sec:pipeline} are held fixed.

\begin{proposition}[reflection invariance]\label{thm:reflection}
Let $I(\theta,t)$ be the frame rendered by the forward model of
\S\ref{sec:pipeline}. Then $I(M\theta,t)=I(\theta,t)$ for every $\theta$ and
$t$, and consequently every sequence likelihood $\mathcal L(\theta)=\prod_t
\ell\bigl(I(\theta,t),\,\text{data}_t\bigr)$ satisfies
$\mathcal L(M\theta)=\mathcal L(\theta)$.
\end{proposition}

\begin{proof}
$M$ commutes with the motion: $M(\tip+(t-t_a)w)=M\tip+(t-t_a)Mw$, so the slice of
$M\theta$ at $t$ is the image under $M$ of the slice of $\theta$ at $t$, with
$m\mapsto Mm$ and $\Sigma_{3D}\mapsto M\Sigma_{3D}M$. The lifted covariance
transforms in the same way, $\Sigma_{\mathrm{lift}}\mapsto
M\Sigma_{\mathrm{lift}}M$: the object lift $r^2(I-\dhat\dhat\T)$ is built from
$\dhat$, and the sensor term is unchanged because $Mnn\T M=nn\T$. We follow the
remaining steps of \S\ref{sec:pipeline} with $\Sigma=\Sigma_{\mathrm{lift}}$,
using $Mn=-n$. The plane residual changes sign, $e=n\cdot m\mapsto n\cdot Mm=-e$,
and the conditioning variance is unchanged, $D=n\T M\Sigma Mn=n\T\Sigma n$; the
visibility $V=\exp(-e^2/2D)$ depends on $e$ only through $e^2$. The conditional
mean and covariance on $\Pi$ are mapped to their images under $M$:
\[
  Mm-M\Sigma Mn\,\frac{(-e)}{D}=M\Bigl(m-\Sigma n\,\frac{e}{D}\Bigr),\qquad
  M\Sigma M-\frac{M\Sigma Mnn\T M\Sigma M}{D}
  =M\Bigl(\Sigma-\frac{\Sigma nn\T\Sigma}{D}\Bigr)M .
\]
Both lie in $\Pi$, on which $M$ is the identity, so their coordinates $\mu_k$
and $C_k$ in the basis $(u_1,u_2)$ are unchanged. The specular angle contracts
$\dhat$ with the beam direction $b$, which lies in $\Pi$, so $M\dhat\cdot
b=\dhat\cdot Mb=\dhat\cdot b$. The point-spread term acts on $C_k$, and the
splat and the maximum act on these invariants only.
\end{proof}

The symmetry is a consequence of the choice of state space and of the rendering
map $I$. The state space distinguishes the two sides of $\Pi$ only through the
signs of $n\cdot\dhat$, $n\cdot\vperp$ and $n\cdot\tip$, and $I$ uses the normal
$n$ only through $e^2$, $D$ and in-plane quantities: the elevational beam
profile of Definition~\ref{def:lift} is an even function of the offset, the
specular response contracts $\dhat$ with a beam direction that lies in $\Pi$,
and the point-spread function acts within $\Pi$. The model therefore does not
discriminate between the two sides of the imaging plane. A rendering map with a
term odd in the elevational offset, for example an elevational beam profile
that is not symmetric about $\Pi$, or an echo that depends on the orientation
of the bevel, would not have this symmetry; no such term is modelled here.

Within the model, $\theta$ and $M\theta$ produce the same B-mode stream, at any
noise level and for any duration. The tracker determines the elevational offset
of the tip as $|z|$, not $z$, and the side of the plane on which the tip lies
is supplied by information from outside the model, such as the known side of
needle entry, a needle guide, or a biplane acquisition; in clinical practice
such information is usually available. The output of the tracker is
a pose modulo reflection, and all tracking errors in this paper are scored
modulo $M$. The symmetry has one consequence that matters for computation.

\begin{corollary}\label{cor:critical}
Let $\theta$ be a state with the shaft in the plane, that is,
$n\cdot\dhat=n\cdot\vperp=n\cdot\tip=0$. If the sequence likelihood $\mathcal L$
of Proposition~\ref{thm:reflection} is differentiable at $\theta$, its gradient
at $\theta$ vanishes in every $M$-odd direction. The same holds for every
differentiable $M$-invariant function of the state.
\end{corollary}

\begin{proof}
By Proposition~\ref{thm:reflection}, $\mathcal L$ is $M$-invariant, and $\theta$
is a fixed point of $M$. For an $M$-invariant differentiable function $f$,
$f(M\theta)=f(\theta)$ gives $\nabla f(\theta)=M\nabla f(M\theta)=M\nabla
f(\theta)$ at a fixed point, so the components of $\nabla f$ on which $M$ acts by
$-1$ are zero.
\end{proof}

The second statement is the one that applies to the tracker, whose objective
adds to the data term a prior centred on the predicted state and, optionally,
the endpoint term of \S\ref{sec:fusion}; when the predicted state lies in the
plane these terms are $M$-invariant as well.

The corollary has a practical consequence. A 2-D detector supplies the tracker
with an initial state in which the shaft lies in the imaging plane, with
$n\cdot\tip=0$ and $n\cdot\dhat=0$. This state is a fixed point of $M$, so the
gradient of the objective in the elevational offset and in the out-of-plane
tilt vanishes there. A gradient-based tracker initialised at this state
therefore remains in the plane, whatever the data. This occurred in the first
implementation, which reported an elevational offset of exactly zero in every
frame of every regime. The bootstrap now starts off the plane; the side is
arbitrary, by Proposition~\ref{thm:reflection}. The same vanishing gradient is
used in \S\ref{sec:steep}: when the observed shaft is dimmer than the model
predicts, an estimate that lies in the plane cannot reduce the modelled
brightness by moving out of it, and the optimiser changes the inclination
instead.

\subsection{What is recovered from motion}\label{sec:motion}

The velocity $w=a\dhat+\vperp$ enters the rendering map only through the mean
$m(t)=\tip+(t-t_a)\,w$ of Proposition~\ref{prop:slice}. A frame rendered at its
anchor time $t=t_a$ has $m=\tip$ and $\Sigma_{3D}=\sL^2\dhat\dhat\T$, and every
later step uses $\dhat$ only through $\dhat/|\dhat|$. Such a frame depends on
the state through the shaft direction, the tip and the amplitude, which are six
of the eleven packed coordinates of Definition~\ref{def:state}; the four
velocity coordinates and the norm of $\dhat$ do not enter it. This describes a
single evaluation of $I$. The velocity is a quantity of the sequence, and it is
recovered from the displacement of the per-frame configuration, as described
below. The six coordinates that one frame does determine are not equally well
determined.

\begin{numcheck}[forward model]\label{nc:info}
At a typical frame the observed information matrix has five null eigenvalues
(four at $10^{-14}$ of the largest, one within $3\times10^{-5}$; the threshold
count is $4$--$6$ over the four frames tested). Among the six observed directions
the softest is consistently a mixture of the elevational offset, the shaft
direction and the amplitude (the degeneracy of
Proposition~\ref{prop:ampdegeneracy}), and the stiffest is the in-plane shaft
direction, which a 2-D detector measures directly. The geometry adds the soft
directions, not the stiff ones.
\end{numcheck}
Two frames at times $t_1<t_2$ determine, each through its own six coordinates,
the tips $\tip(t_1)$ and $\tip(t_2)$ and the shaft direction, and the model
relates them by
\[
  \tip(t_2)-\tip(t_1)=(t_2-t_1)\,w .
\]
Equivalently, with the anchor held fixed, $I(\theta,t)$ for $t\neq t_a$ depends
on $w$ through $(t-t_a)\,w$, so a likelihood over two or more frames is
informative about the velocity. The three parts of $w$ are recovered with
different accuracy, inherited from the per-frame coordinates that carry them.
The in-plane part of $\vperp$ displaces the bright line transversally to itself
and is carried by the stiffest per-frame direction. The axial speed $a$ slides
the shaft within its own silhouette, so the image changes only at the ends of
the shaft, and $a$ is carried by the axial position of the tip. The elevational
part $n\cdot w$ is carried by the change of $|n\cdot\tip|$ through the
visibility. It is therefore determined jointly with $n\cdot\tip$ up to the
common sign of \S\ref{sec:reflection}, and only under the gain condition of
Proposition~\ref{prop:ampdegeneracy}.

The tracker of \S\ref{sec:tracker} uses the motion as follows. The state is
re-anchored at every frame, so each frame is rendered at its anchor time and
its data term determines the six coordinates above; the gradient of that data
term in $(a,\vperp)$ is zero. The velocity enters through the prediction
$\tip+(t_{i+1}-t_i)\,w$, which is the centre of the Gaussian prior on the tip at
the next frame, and it is estimated from the displacement relation above: after
each frame, $w$ is fitted to the most recent per-frame tips, and $a$ and
$\vperp$ are its components along and across $\dhat$ (\S\ref{sec:velocity}).
Section~\ref{sec:kwavevel} reports how well the three parts of $w$ are
recovered on the $k$-Wave frames.

\subsection{The gain and the distance from the plane}

\begin{proposition}\label{prop:ampdegeneracy}
If $n\cdot\dhat=0$, every shaft point has the same elevational offset $e$, and
the rendered frame depends on $(A,e)$ only through the product $A\,V(e)$. With a
free amplitude, $|e|$ is unidentifiable from a single frame. If $n\cdot\dhat\ne0$
the shaft points sit at offsets $e+s\,n\cdot\dhat$, $s\in[-L,0]$, and the ratio
of brightness along the shaft, $V(e+s\,n\cdot\dhat)/V(e)$, is independent of $A$
and strictly monotone in $|e|$, so $|e|$ is identifiable.
\end{proposition}

\begin{proof}
The first claim is Definition~\ref{def:vis}. For the second,
$\log V(e+s\delta)-\log V(e)=-(2es\delta+s^2\delta^2)/2D$ is linear in $e$ with
nonzero slope for $s\delta\ne0$.
\end{proof}

Once the reflection ambiguity is accepted, $|z|$ is therefore identifiable only
if the brightness is pinned: by a calibrated amplitude (the gauge and the machine
gain are both known before insertion), or by an oblique shaft, whose points lie
at different $|z|$ and whose brightness gradient along the shaft cannot be
imitated by a global gain. Both are available in practice, and one of them must
be arranged.

\begin{numcheck}[tracker]\label{nc:gain}
Mean $|z|$ error over three true offsets $0.4$--$1.8\mm$: with a free amplitude,
$0.47\mm$ for a shaft parallel to the plane and $0.00\mm$ at $4.5\dg$ azimuth;
with a calibrated amplitude, $0.00\mm$ throughout. The free-amplitude estimates of
$A$ ranged over $0.34$--$0.94$ against a true $0.92$.
\end{numcheck}

The gradient-along-the-shaft cue of Proposition~\ref{prop:ampdegeneracy} is also
a vulnerability: any \emph{other} source of a brightness gradient along the
shaft is interpreted as elevation. Section~\ref{sec:kwave} exhibits one.

\subsection{Extrapolating the tip past the crossing}

When the tip has left the slab but the shaft is still visible, which is the
case of greatest clinical interest, the tracker must place the tip beyond the
point where the line crosses $\Pi$.

\begin{remark}[the lever of the extrapolation]\label{rem:lever}
Let the line $\{\tip+s\dhat\}$ meet $\Pi$ at azimuth $\varepsilon$, so that
$|n\cdot\dhat|=\sin\varepsilon$. The tip lies at arc distance
\[
  s^*=\frac{|n\cdot\tip|}{\sin\varepsilon}
\]
beyond the crossing. An error $\delta$ in the elevational offset $n\cdot\tip$
therefore displaces the extrapolated tip along the shaft by
$\delta/\sin\varepsilon$, and a small error $\delta\varepsilon$ in the azimuth
displaces it by $s^*\cot\varepsilon\,\delta\varepsilon$ to first order. We call
the factor $1/\sin\varepsilon$ the \emph{lever} of the extrapolation. It is
$57$ at $1\dg$, $12.7$ at $4.5\dg$ and $5.8$ at $10\dg$.
\end{remark}

The evidence for $\varepsilon$ rests moreover on a short baseline: at $4.5\dg$ a
shaft visible over $24\mm$ spans $1.9\mm$ of elevation. The 2-D detector is not
more accurate on these frames; it does not extrapolate and reports the end of
the visible streak, so its error is bounded and not amplified. The tracker
knows the lever exactly, and it should report the lever with the estimate: a
single accuracy figure is uninformative without the azimuth.

For example, at $4.5\dg$ an error of $0.1\mm$ in $n\cdot\tip$ becomes $1.27\mm$
at the tip, and an error of $0.5\dg$ in $\varepsilon$, with the tip $20\mm$
beyond the crossing, becomes $2.2\mm$. On the $k$-Wave frames of \S\ref{sec:kwave} the median tip error on the
frames where the tip is outside the slab is $6.6\mm$ in \regime{oblique} and
$4.9\mm$ in \regime{exit\_cv}, against $0.66$ and $0.67\mm$ over the whole
sequence.

\section{The tracker}\label{sec:tracker}

The tracker is a warm-started per-frame maximum-a-posteriori
estimate of the needle state of Definition~\ref{def:state} under the rendering
map of \S\ref{sec:pipeline}, in which the velocity coordinates act through the
prediction as described in \S\ref{sec:motion} and are estimated from the
sequence of tips (\S\ref{sec:velocity}). It uses the lift of
Definition~\ref{def:lift}, a static background model from pre-insertion frames,
the Rayleigh data term, a RANSAC line bootstrap \cite{fischler1981} on the first
frame started deliberately off-plane (Corollary~\ref{cor:critical}), and a Laplace
covariance. All arithmetic is in float64 and the state is re-anchored at every
frame: recovering $\sL^2=s_{aa}-s_{ab}^2/s_{bb}$ is a cancellation of relative
size $1+(a\st/\sL)^2$, which the library's float32 default loses at wide
presence windows.

\subsection{Fusion with the detector}\label{sec:fusion}

The geometry and a 2-D detector are complementary. The data term determines the
shaft line and its distance from the plane, and it observes the position of the
tip along that line only weakly, because a needle sliding within its own
silhouette changes the image only at the ends of the shaft
(\S\ref{sec:motion}). A detector does not infer the tip; it reports the end of
the bright run. The detector used here is the RANSAC 2-D line detector of the
bootstrap, run independently on every frame. In the fusion the detector's
endpoint enters as an observation of the axial coordinate alone, projected on
the predicted in-plane shaft direction so that it cannot perturb the two
directions that the geometry already determines. The observation is optionally
\emph{gated} by the model's own predicted tip visibility
(Definition~\ref{def:vis}), so that it is ignored when the model places the tip
outside the slab; there the endpoint is the end of the visible streak and not
the tip. We write \code{geometry} for the tracker without the endpoint term
and \code{gated} for the tracker with the gated term. The fusion requires a
detector, at $70$--$150\ms$ per frame, so the method is geometry on top of a
detector rather than an alternative to one.

\subsection{Velocity estimation}\label{sec:velocity}

The bootstrap sets $a=8\mm/\mathrm{s}$ and $\vperp=0$. From the fourth frame
on, after the fit of each frame, the velocity $w$ is the least-squares slope
against time of the last eight per-frame tips, which is $0.4\s$ of data at $20$
frames per second, and the state takes $a=w\cdot\dhat$ and
$\vperp=w-a\dhat$. A frame contributes to this fit only if the predicted
visibility of the tip (Definition~\ref{def:vis}) is at least $0.3$; otherwise
the velocity keeps its last value. The gate is necessary. Once the tip has left
the slab, its per-frame estimate remains at the visible end of the shaft, and a
velocity fitted to such tips tends to zero, so that the prediction no longer
advances (\S\ref{sec:kwavevel}). With the gate, the velocity estimated while
the tip was visible carries the prediction through the frames in which it is
not.

\subsection{Runtime and covariance calibration}\label{sec:runtime}

Pure PyTorch, float64, four CPU threads: the cheapest configuration that still
tracks is four optimiser iterations per frame at $382\ms$; an exact
region-of-interest crop of the render (bit-identical pixels, $2$ ulps on the
loss) brings this to $155$--$216\ms$, about $5$--$6\,$Hz. The cost is the render,
once per iteration, not the state. On frames generated by the forward model (\S\ref{sec:pipeline}) the Laplace covariance is
over-confident by $12$--$20\times$, and the reason is
quantitative: the data term treats $43{,}200$ pixels as independent while speckle
is correlated over the point-spread function, about $11$ pixels per resolution
cell. Calibrated covariances require a correlated noise model or an empirical
inflation; until one is in place the eigenstructure is usable and the diagonal
is not.

\section{Evaluation on full-wave simulated B-mode}\label{sec:kwave}

The tracker is evaluated on B-mode frames generated by physics that is not
represented in its forward model: a three-dimensional $k$-Wave simulation \cite{treeby2010}
of $420\times300\times144$ cells at $0.1\mm$ ($18.1$M cells) containing a steel
cylinder in attenuating, scattering tissue with fascia sheets, imaged by a
$128$-element $4\,$MHz linear array with a lens focused at $18\mm$ elevationally,
one plane-wave transmit per frame \cite{montaldo2009}, delay-and-sum beamforming
at $f/0.5$, a time-gain curve fitted once on a background frame, and $20\,$dB
electronic noise. Everything that the forward model of \S\ref{sec:plane}
\emph{assumes} (the Gaussian slab, the specular law, the Gaussian point-spread
function, per-frame speckle) is here emergent.

\subsection{Regimes, baseline and scoring}\label{sec:regimes}

Six insertion regimes are simulated (Table~\ref{tab:regimes}), each a sequence
of $50$ frames at $20$ frames per second over a $30\times35\mm$ field. Three seeds were
rendered, each with its own realisation of the tissue and of the electronic
noise. A seed takes $302$ transmits of about $110\s$ each on one GPU, about
nine GPU-hours, and the gain is set once per seed
so that frame $0$ of \regime{in\_plane} has the model's shaft brightness. Eight
needle-free frames serve as the background reference, which a real system also
has.

\begin{table}[t]
\centering
\begin{tabular}{ll}\toprule
regime & what it tests\\\midrule
\regime{in\_plane} & baseline; shaft in the plane throughout\\
\regime{oblique} & tip leaves the slab while the mid-shaft stays visible\\
\regime{exit\_cv} & a dropout by constant-velocity motion, inside the model class\\
\regime{dropout} & the sonographer's hand drifts, then corrects: outside the model class\\
\regime{steep} & $52\dg$ insertion: geometrically visible, specularly faded\\
\regime{bevel} & follow-the-leader arc, $R=320\mm$ (18G in soft tissue): outside the class\\\bottomrule
\end{tabular}
\caption{The six insertion regimes.}
\label{tab:regimes}
\end{table}

\begin{figure}[t]
\centering
\includegraphics[width=\linewidth]{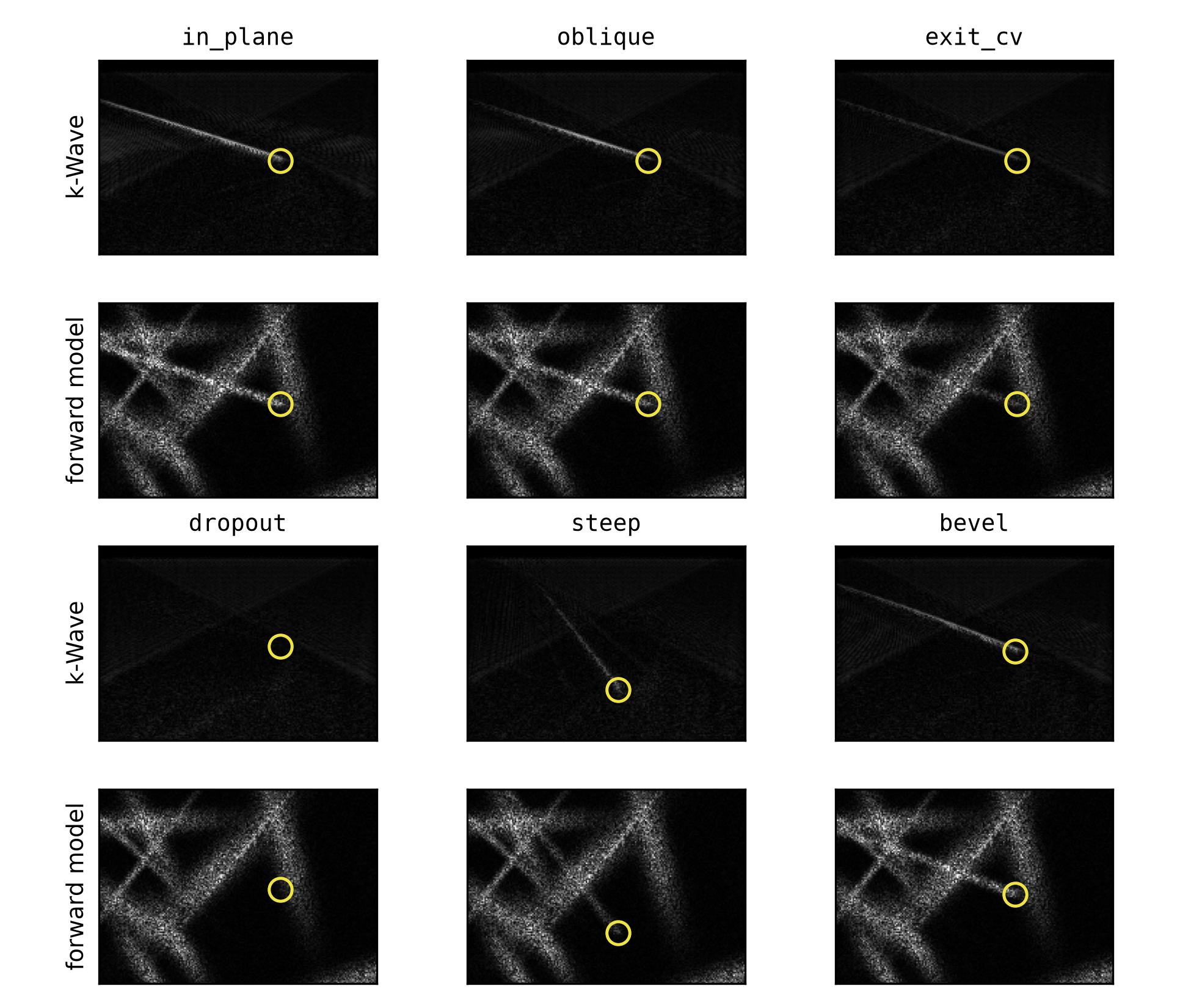}
\caption{Frame $25$ of each regime, seed~1, from the full-wave simulator
($k$-Wave) and from the tracker's own forward model of the same state, on the
same grey scale. The circle marks the true tip, projected onto the imaging
plane.}
\label{fig:kwave}
\end{figure}

The baseline is the 2-D detector of \S\ref{sec:fusion}, allowed to report $z=0$
and zero azimuth, which is all that a 2-D detector can report. Using one front
end for the baseline and for the bootstrap means that any difference is
attributable to the geometry rather than to a better detector. All tip errors
are 3-D and scored modulo the reflection $M$ of \S\ref{sec:reflection}. The
tracker was run unchanged on the $k$-Wave frames and, for reference, on frames
of the same kinematics generated by its own forward model with tissue clutter and Rayleigh speckle
(\S\ref{sec:pipeline}), which we call the synthetic frames
(Figure~\ref{fig:kwave}). The synthetic frames serve as a reference in the
figures and in the diagnosis of \S\ref{sec:steep}; errors on them are not
evidence of accuracy.

\subsection{What the physics agrees with}

\begin{figure}[t]
\centering
\includegraphics[width=\linewidth]{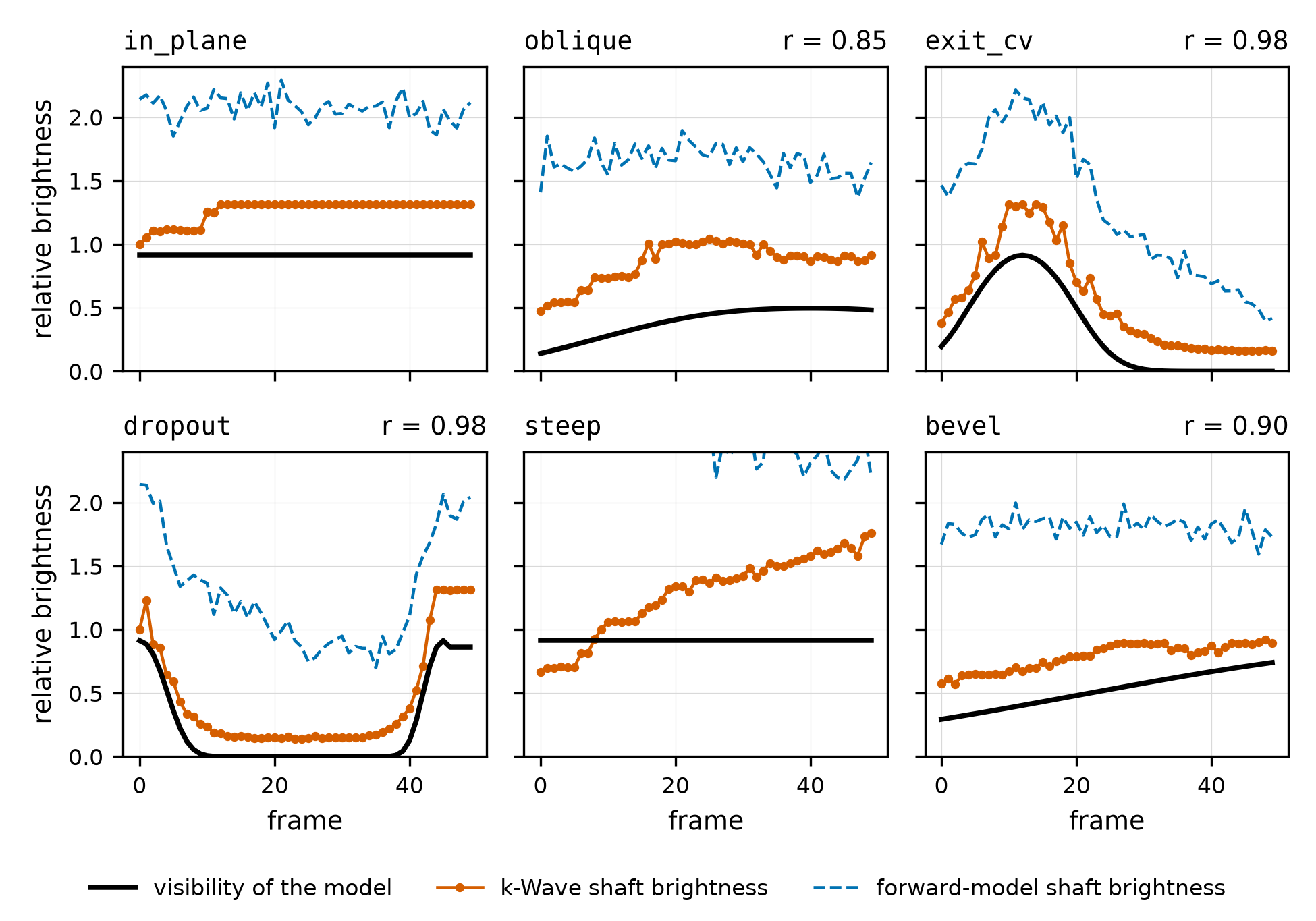}
\caption{Shaft brightness along the sequence against the visibility scalar of
the model, per regime, for seed~1. Black, thick: the visibility scalar. Orange,
with dots: the $k$-Wave shaft brightness. Blue, dashed: the brightness of the
synthetic shaft, which in \regime{steep} lies mostly above the plotted range.
Both brightnesses are divided by the model's peak shaft brightness. The
$k$-Wave frames are clipped at unit brightness, which is $1.32$ in these units
and is the level at which the orange curve is flat in \regime{in\_plane} and
\regime{dropout}. The correlation $r$ between the $k$-Wave brightness and the
visibility is given where the visibility varies.}
\label{fig:vis}
\end{figure}

\emph{The visibility law.} In the four regimes where the needle leaves the
plane, the $k$-Wave shaft brightness, a windowed maximum along the true
centreline with no renderer in between, follows the model's visibility scalar at
$r=0.98$--$0.99$ (\regime{exit\_cv}), $0.98$--$0.99$ (\regime{dropout}),
$0.77$--$0.90$ (\regime{bevel}) and $0.69$--$0.85$ (\regime{oblique}) over the
three seeds; Figure~\ref{fig:vis} shows seed~1. The remaining measurements of
this subsection and those of the next are on seed~1. This is the visibility
law of \S\ref{sec:plane} measured outside the model, and it is the reason the
visibility scalar is a prediction.

\emph{The specular law.} The model says a $52\dg$ shaft returns $0.35$ of what a
$20\dg$ shaft returns; $k$-Wave puts the ratio between $0.23$ and $0.47$ over the
\regime{steep} sequence, $0.37$ at the median. The value $\kappa=0.5$ is
therefore within the measured range.

\emph{The point-spread function.} Point targets at $12\mm$ depth come back
$0.34\mm$ lateral and $0.17$--$0.25\mm$ axial ($1\sigma$) against the model's
$0.35\times0.20$.

\subsection{What it disagrees with}

\emph{The slab is wider than $0.6\mm$ and is not Gaussian.} A point target's
brightness against elevational offset at $12\mm$: $1.00$ at $0$, $0.93$ at
$0.5\mm$, $0.59$ at $1.0$, $0.17$ at $1.5$, $0.07$ at $2.0$: flat-topped, then
steep; a Gaussian fit gives $\se=0.85\mm$. The $k$-Wave shaft accordingly fades
later than the model and bottoms out at $0.15$--$0.20$ of its in-plane value
where the model goes to zero.

\emph{Brightness depends on depth.} With the needle in the plane throughout, the
$k$-Wave shaft brightens by at least $1.3\times$ over the \regime{in\_plane} sequence
(its brightness reaches the clipping level of the frames at frame $12$) and
$2.7\times$ over \regime{steep}, and within a frame along the shaft by $+64\%$
per $10\mm$ of depth on \regime{in\_plane} and $+88\%$ on \regime{steep}.
The model's amplitude and slab width are constants. Two measurements locate the
source of the gradient. First, the frames
carry a time-gain compensation that flattens the mean speckle brightness, and
it rises from $0.5$ at $2\mm$ to $4.0$ at $22\mm$. With that gain divided
out, the \regime{steep} shaft does not brighten with depth: its brightness is
greatest at $8$--$12\mm$ and falls to $0.4$ of that value at $20$--$24\mm$.
The gradient is therefore one of the shaft relative to the speckle: the specular
echo of the shaft decays with depth more slowly than the diffuse echo to which
the gain is fitted. Second, the \regime{steep} sequence was rendered again with
the lens focus moved from $18\mm$ to $9\mm$. Under one measurement applied to
both renders, the within-frame gradient falls from $+79\%$ to $+61\%$ per
$10\mm$ and the brightening over the sequence from $2.3\times$ to
$1.7\times$, and the tracker fails as before (median tip error $11.3\mm$ for
the geometry and $4.4\mm$ gated, against $12.6$ and $7.2$; both pairs were
computed on one machine, which is not that of Table~\ref{tab:kwave}). The position of the
lens focus accounts for a part of the gradient (a quarter of the within-frame
figure); the remainder is present with the focus at $9\mm$, where the shaft moves away from the focus
for most of the sequence. Why the specular echo decays more slowly than the
speckle has not been isolated.

\subsection{Tracking results}\label{sec:kwaveresults}

Table~\ref{tab:kwave} gives the tip error over the three seeds, for the
tracker with the velocity estimated as in \S\ref{sec:velocity} and, for
comparison, with the velocity fixed at its bootstrap value.

\begin{table}[t]
\centering\footnotesize
\begin{tabular}{lrrrrr}\toprule
 & & \multicolumn{2}{c}{velocity fixed} & \multicolumn{2}{c}{velocity estimated}\\
 \cmidrule(lr){3-4}\cmidrule(lr){5-6}
regime & detector & geometry & gated & geometry & gated\\\midrule
\regime{in\_plane} & 0.50 (0.46--0.51) & 0.64 (0.52--0.68) & 0.65 (0.54--0.67) & 0.62 (0.51--0.69) & 0.63 (0.53--0.70)\\
\regime{oblique} & 0.97 (0.95--0.97) & 0.68 (0.66--0.73) & 0.68 (0.67--0.71) & 0.66 (0.65--0.71) & 0.66 (0.64--0.71)\\
\regime{exit\_cv} & 1.07 (1.06--1.08) & 0.69 (0.64--0.74) & 0.69 (0.63--0.70) & 0.67 (0.64--0.74) & 0.67 (0.63--0.71)\\
\regime{dropout} & 5.53 (4.51--5.68) & 3.01 (2.69--3.69) & 3.25 (2.85--3.30) & 2.62 (1.63--6.80) & 2.59 (2.57--6.17)\\
\regime{steep} & 0.88 (0.85--0.95) & 11.71 (8.81--12.68) & 5.62 (5.15--6.12) & 11.71 (8.81--12.68) & 5.62 (5.15--6.12)\\
\regime{bevel} & 0.86 (0.69--0.86) & 0.69 (0.61--0.71) & 0.69 (0.61--0.74) & 0.71 (0.64--0.71) & 0.70 (0.63--0.70)\\
\bottomrule
\end{tabular}
\caption{Median 3-D tip error in mm on the $k$-Wave frames: the median over
three seeds of the per-run median, with the range over the seeds in
parentheses.}
\label{tab:kwave}
\end{table}

We describe the results for the tracker with the velocity estimated; the two
variants are compared in \S\ref{sec:kwavevel}. In \regime{oblique} and
\regime{exit\_cv}, where the tip leaves the slab, the geometry has a lower
error than the detector in every seed, on frames it did not generate. In
\regime{dropout} it is lower at the median and in two of the three seeds
($1.63$, $6.80$ and $2.62\mm$ against $4.51$, $5.53$ and $5.68\mm$), and in
\regime{bevel} in two of the three seeds. On \regime{in\_plane} the detector is
lower in every seed, by $0.05$--$0.19\mm$. There the truth lies in the plane,
which the detector reports by construction, and the error of the geometry
has an elevational component of $0.41\mm$ ($0.35$--$0.46$) beside an axial
component of $0.41\mm$ and a transverse one of $0.12\mm$: within the slab the
visibility is nearly flat in the offset, and the offset is correspondingly
poorly determined. The $90$th percentile of the error is lower for the
geometry in every regime except \regime{steep}; in \regime{in\_plane} it is
$0.95\mm$ against $4.00\mm$, because the detector occasionally reports a
wrong endpoint. On the frames where the tip is outside the slab the geometry has
the lower error in \regime{dropout} ($2.61\mm$ against $11.84\mm$, medians
over the seeds) and in \regime{oblique} ($6.61$ against $8.19$), and the
higher error in \regime{exit\_cv} ($4.86$ against $3.97$). \regime{steep} is
the exception in every seed ($8.8$--$12.7\mm$ for the geometry), and it is not
a tail effect: the geometry is off the needle for the whole sequence.

\subsection{The velocity}\label{sec:kwavevel}

Table~\ref{tab:velocity} gives the estimated insertion speed. The true speed is
$10\mm/\mathrm{s}$ in every regime and the bootstrap value is
$8\mm/\mathrm{s}$.

\begin{table}[t]
\centering\small
\begin{tabular}{lrrr}\toprule
regime & seed 1 & seed 2 & seed 3\\\midrule
\regime{in\_plane} & 10.1 & 9.9 & 9.8\\
\regime{oblique} & 9.5 & 10.2 & 9.7\\
\regime{exit\_cv} & 10.1 & 10.6 & 10.1\\
\regime{dropout} & 10.3 & 9.0 & 9.3\\
\regime{steep} & 8.2 & 7.8 & 8.1\\
\regime{bevel} & 10.1 & 10.4 & 10.1\\\bottomrule
\end{tabular}
\caption{Estimated axial speed $a$ in $\mathrm{mm/s}$ on the $k$-Wave frames
(\code{geometry}): the median over frames $10$--$49$ of each run. The true
value is $10$ and the bootstrap value $8$.}
\label{tab:velocity}
\end{table}

In five regimes the estimate leaves the bootstrap value within a few frames
and its median lies between $9.0$ and $10.6\mm/\mathrm{s}$; the median
absolute error per frame is $0.1$--$1.0\mm/\mathrm{s}$. In \regime{steep} the
estimate stays near the bootstrap value: the track is lost
(\S\ref{sec:steep}) and places the tip outside the slab, so the gate of
\S\ref{sec:velocity} does not open. The three parts of $w$ are recovered with
the different accuracies anticipated in \S\ref{sec:motion}. The in-plane part
of $\vperp$ has a median error of $0.1$--$0.4\mm/\mathrm{s}$ (and
$0.7\mm/\mathrm{s}$ in one \regime{dropout} run). The elevational part is
poorly determined: its error, taken modulo the reflection, is
$0.1$--$2\mm/\mathrm{s}$ (and $5\mm/\mathrm{s}$ in one \regime{dropout} run),
against a true elevational velocity of $1.5\mm/\mathrm{s}$ in
\regime{exit\_cv} and zero in the other regimes.

The effect of the estimate on the tip error is small. In \regime{in\_plane},
\regime{oblique}, \regime{exit\_cv} and \regime{bevel} the medians of
Table~\ref{tab:kwave} with the velocity fixed and estimated differ by at most
$0.02\mm$. The speed error of the fixed velocity, $2\mm/\mathrm{s}$, displaces
the prediction by $0.1\mm$ per frame, which the data term corrects. In
\regime{dropout} the median is lower with the estimate ($2.62$ against
$3.01\mm$) and the spread over the seeds is wider ($1.63$--$6.80$ against
$2.69$--$3.69\mm$): the needle is unseen for $1.55\s$, and an error in the
velocity held through that interval is not corrected.

Without the gate the estimate fails. In \regime{dropout} the median tip error
is then $13.75\mm$ ($13.18$--$20.95$) for the geometry: when the tip leaves
the slab the per-frame tips stop advancing, the fitted speed falls to zero and
below, and the prediction does not reach the place where the needle
reappears. The gate was introduced after this observation on the same three
seeds, and its threshold of $0.3$ and the window of eight frames were set once
and not tuned.

\subsection{The failure at steep insertion}\label{sec:steep}

\begin{figure}[t]
\centering
\includegraphics[width=\linewidth]{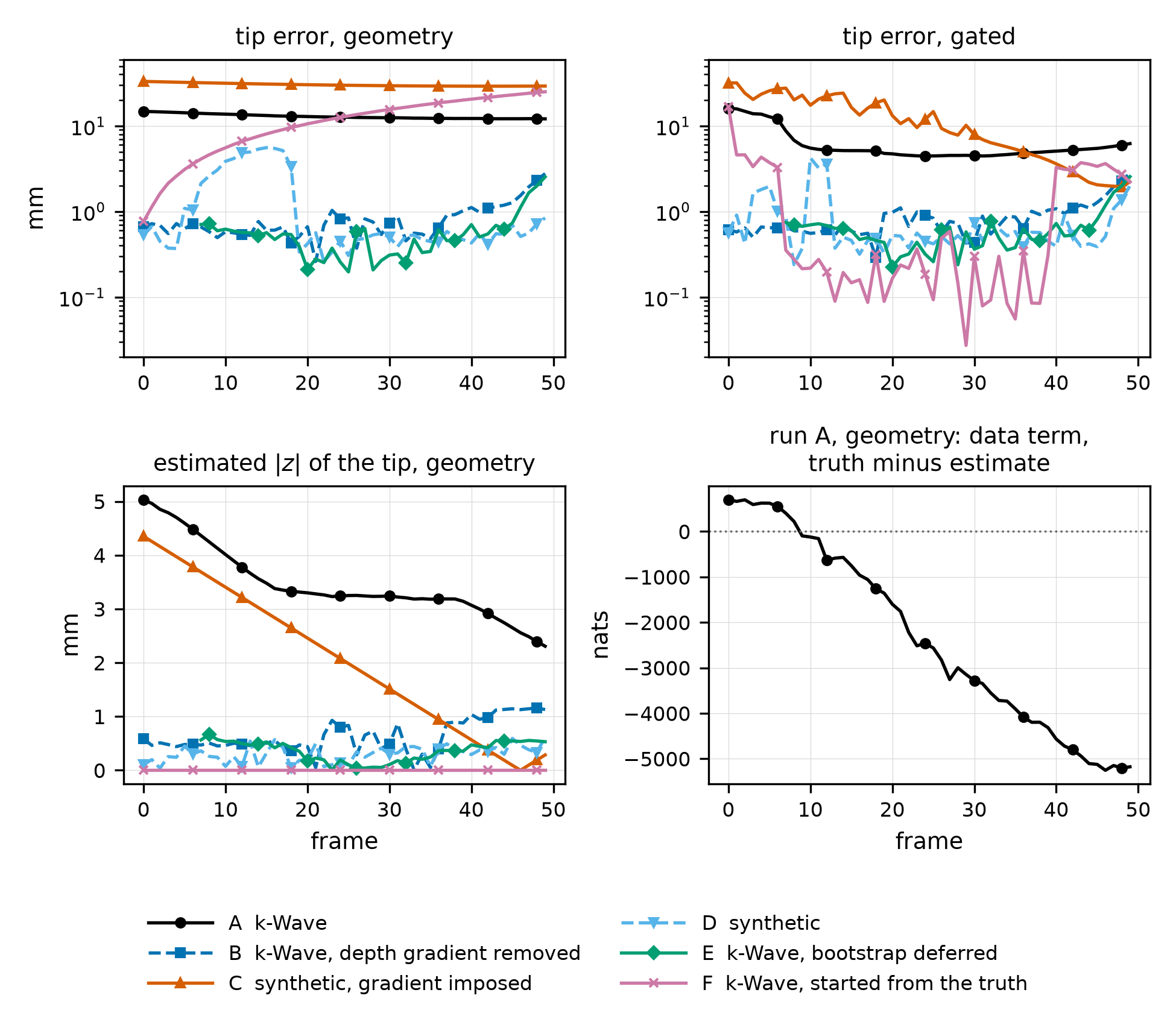}
\caption{The six runs A--F of Table~\ref{tab:steep} on the \regime{steep}
sequence, frame by frame; each run has its own colour, line style and marker.
Top: tip error for the geometry (left) and with the endpoint term (right), on
a logarithmic scale. Bottom left: the estimated $|z|$ of the tip for the
geometry; the truth is zero, and run F is exactly zero. Bottom right: for
run A, the data term at the ground truth minus the data term at the estimate;
a positive value means that the ground truth scores worse.}
\label{fig:steep}
\end{figure}

In \regime{steep} the tracker is off the needle for the whole sequence, in
every seed. This subsection records how the failure was analysed and states its
mechanism. The numbers are in Table~\ref{tab:steep} and
Figure~\ref{fig:steep}.

\emph{The observation.} Along the $k$-Wave shaft the brightness increases with
depth, so that the shallow part of a steep shaft is several times dimmer than
the deep part. The rendering map has no such term: its shaft has constant
brightness. During the first frames of the sequence, when only the shallow part
of the needle is in the image, the observed shaft is therefore much dimmer than
the model predicts.

\begin{table}[t]
\centering\small
\begin{tabular}{llrrr}\toprule
run & frames and initial state & geometry & gated & start\\\midrule
A & $k$-Wave, as in Table~\ref{tab:kwave} & 12.68 & 5.15 & 15.4\\
B & $k$-Wave, depth gradient divided out & 0.69 & 0.71 & 0.9\\
C & synthetic, the same gradient multiplied in & 29.94 & 10.42 & 29.7\\
D & synthetic, unchanged & 0.54 & 0.52 & 0.8\\
E & $k$-Wave, bootstrap deferred to frame 7 & 0.54 & 0.58 & 1.0\\
F & $k$-Wave, started from the ground truth at frame 0 & 12.86 & 0.30 & 0.0\\\bottomrule
\end{tabular}
\caption{Six diagnostic runs on the \regime{steep} sequence: median tip error in mm on seed~1 with the
velocity fixed, and the error of the state from which each track starts.}
\label{tab:steep}
\end{table}

\emph{The cause.} The depth dependence of the brightness is the cause. When it
is divided out of the $k$-Wave frames the track is restored (run~B), and when
it is multiplied into the synthetic frames, on which the tracker otherwise
holds (run~D), the track is lost (run~C).

\emph{The initial state.} In run~A the track starts from the detector's line
in frame $0$. The shallow shaft is too dim for the detector, which reports a
line far from the needle and finds the needle only some frames later. The
warm-started fit does not leave the neighbourhood of the wrong initial state.
Under the tracker's own likelihood the ground truth scores worse than the
estimate in the first frames, where the shaft is dim and the model is wrong,
and better in all later frames; the descent is local and does not reach it. If
the bootstrap is deferred to the first frame from which three consecutive
detections advance as an inserted needle does, each step between half and twice
the nominal advance per frame, the track holds from that frame on with the
accuracy obtained on synthetic frames (run~E). Agreement between consecutive
detections alone is not a sufficient rule, since a stable false detection
satisfies it.

\emph{A correct initial state is not sufficient.} Run~F starts from the exact
ground-truth state at frame $0$, and the geometry still loses the needle: the
estimated tip falls behind the true tip by the advance of the needle in each
frame. We excluded three explanations. The region of interest has no effect.
The estimated axial speed is correct throughout. The likelihood, as a function
of the position of the tip along the shaft, has a single minimum at the truth
once the shaft is visible, and a single-frame fit started several millimetres
behind the true tip returns to it. We then replaced the components of a correct
state, one at a time, by those of the tracked state. The shaft direction alone
reproduces the failure, and no other component has an effect. In the fit of
frame $0$ the estimated inclination increases by about $30\dg$, and it remains
at that value.

\emph{The mechanism.} The model can lower the brightness of its shaft in three
ways: through the amplitude, through the elevational offset (the visibility of
Definition~\ref{def:vis}), and through the inclination (the specular factor
$S(\psi)$). The amplitude is fixed by calibration. The ground-truth state of
this regime lies in the plane and is a fixed point of $M$, so by
Corollary~\ref{cor:critical} the gradient of the objective in the elevational
offset and in the out-of-plane tilt vanishes there; the estimate stays in the
plane, and in run~F both quantities are exactly zero in every frame. The
inclination is the only remaining parameter that dims the model, and the
optimiser increases it until the modelled shaft is as dark as the observed one.
While the shaft is dim the image does not contradict the wrong direction. When
the shaft becomes visible the direction is already wrong, and the warm-started
fit does not recover it. Started from the ground truth at frame $7$ instead of
frame $0$, the same run holds.

\emph{What removes the failure.} There are two remedies, and they correspond
to runs E and~B. The first is to defer the bootstrap until the shaft is
visible, by the rule above, which the tracker can apply without outside
information; the tracker then holds at steep insertion, on frames that its
model did not generate, from the frame at which the shaft becomes visible and
not from entry. The second is a depth term in the brightness model; in run~B it
was applied by hand to the frames, and it is not part of the tracker. The
endpoint term of \S\ref{sec:fusion} keeps the track when the initial state is
correct (run~F, gated), and does not when the track starts from the detector's
line in frame $0$ (run~A, gated).

\subsection{Strengths and weaknesses}\label{sec:summary}

The evaluation shows the following for the tracker on frames that its forward
model did not generate.

\emph{Strengths.}
\begin{itemize}[leftmargin=2em]
\item The visibility scalar of Definition~\ref{def:vis} predicts the
  brightness of the shaft as it leaves the plane ($r=0.69$--$0.99$), and the
  specular law and the point-spread widths are within the measured ranges.
\item Where the tip leaves the slab the tip error is lower than that of the
  2-D detector: in every seed in \regime{oblique} and \regime{exit\_cv}, and
  at the median in \regime{dropout}.
\item The $90$th percentile of the tip error is lower than the detector's in
  five of the six regimes.
\item The insertion speed and the in-plane transverse velocity are recovered
  from the image sequence.
\item The constant-velocity prediction carries the tip through $1.55\s$ in
  which the needle is not seen (\regime{dropout}), provided the velocity is
  not updated from frames in which the tip is not visible.
\end{itemize}

\emph{Weaknesses.}
\begin{itemize}[leftmargin=2em]
\item At steep insertion the tracker loses the needle in every seed. The cause
  is a depth dependence of the brightness that the model lacks, acting through
  the bootstrap; deferring the bootstrap removes the failure
  (\S\ref{sec:steep}).
\item When the needle stays in the plane the tracker is less accurate than the
  detector at the median, by $0.05$--$0.19\mm$, because it estimates an
  elevational offset that the detector sets to zero.
\item The elevational part of the velocity is poorly determined, and the side of
  the plane is not determined (\S\ref{sec:reflection}).
\item Beyond the plane crossing the tip is extrapolated, and the error on
  those frames is several millimetres ($2.6$--$6.6\mm$ at the median).
\item With the velocity estimated, the error in \regime{dropout} varies
  between seeds by a factor of four.
\item The velocity is fitted to the per-frame tips and is not a joint estimate
  over a window of frames, and its gate was introduced on the evaluation data
  (\S\ref{sec:kwavevel}).
\item Initialisation and re-acquisition rely on a 2-D detector and, by
  \S\ref{sec:steep}, on a rule for when to trust it.
\item The fusion gains of \S\ref{sec:fusion} were tuned on one seed of one
  regime of forward-model frames.
\item The covariance reported by the tracker is over-confident by an order of
  magnitude (\S\ref{sec:runtime}), and no correction is implemented.
\end{itemize}

\emph{Limits of the evaluation.} No real data are used. The frames are
$k$-Wave simulations, and the accuracies above are not clinical accuracies.
The tissue model is a simplification: there are no reverberation or comet-tail
artefacts, the transmit is a plane wave, and the tip is a blunt cylinder. The
tracking results are at three seeds and one scanner configuration; the other
measurements and the diagnostic runs of \S\ref{sec:steep} are at one seed. The
cost is about nine GPU-hours per six-regime seed. The tracks were computed on
one machine. The same tracks computed on other processors differ in the per-run
median by at most $0.05\mm$ in \regime{in\_plane}, \regime{oblique},
\regime{exit\_cv} and \regime{bevel}, by up to $0.5\mm$ in \regime{dropout},
and by $3\mm$ in one gated run of \regime{steep}; these are the regimes in
which the estimate is far from the needle for part of the sequence, and a
warm-started descent then ends in a different basin. The statements of
\S\ref{sec:limits} are derivations and do not depend on the evaluation.

\section{Conclusion}\label{sec:conclusion}

We have presented a needle tracker for 2-D ultrasound whose state is a single
$\Gr(2,4)$ primitive and whose rendering map consists of two Schur complements,
one on time and one on the imaging plane. The assumptions of the model fix the
form of every estimate: a single crossing of the plane, a pose modulo
reflection, a velocity that is determined only across frames, and a tip beyond
the crossing that is extrapolated through the lever $1/\sin\varepsilon$. On
frames from a full-wave simulation independent of the forward model, the
tracker has a lower tip error than a 2-D detector where the tip leaves the slab,
and it recovers the insertion speed. It is slightly less accurate than the
detector when the needle stays in the plane, and it determines the elevational
part of the velocity poorly. It fails at steep insertion. The cause is a depth
dependence of the brightness that the model lacks, acting through the critical
point of Corollary~\ref{cor:critical}, and deferring the bootstrap until the
shaft is visible removes the failure. The evaluation uses simulated frames
only; frames from a phantom or from clinical practice are the next test.

\subsection*{Code and data availability}
The tracker, the experiment scripts, the test suite and the result files
behind every number in this paper are in
\url{https://github.com/Zentrum-fur-nachhaltige-Algorithmik/NeedleTracking}.
The $\Gr(2,4)$ pipeline is in
\url{https://github.com/Zentrum-fur-nachhaltige-Algorithmik/gr24-pipeline}.
All data are synthetic and are regenerated by the scripts; no patient or
phantom data were used. Table~\ref{tab:repro} lists, for each table, figure
and numerical statement of this paper, the script in \code{experiments/} that
produces it and the result file in \code{results/} that holds it.
The numbers of this paper were produced with version \code{v1.0.0} of both
repositories. The code in both repositories was generated using Claude
(Anthropic), a large language model; the authors are responsible for its
content.

\begin{table}[h]
\centering\footnotesize
\begin{tabular}{lll}\toprule
item & script & result file\\\midrule
Numerical check~\ref{nc:info} & \code{exp6\_observability.py} & \code{exp6\_observability.json}\\
Numerical check~\ref{nc:gain} & \code{exp7\_outofplane.py} & \code{exp7\_outofplane.json}\\
\S\ref{sec:tracker}, loss of precision in float32 & \code{exp1\_geometry.py} & \code{exp1\_geometry.json}\\
\S\ref{sec:runtime}, runtime & \code{exp5\_runtime.py} & \code{exp5\_runtime.json}\\
\S\ref{sec:runtime}, covariance & \code{exp6\_observability.py} & \code{exp6\_observability.json}\\
$k$-Wave frames & \code{modal\_wavesim.py} & \code{exp15\_kwave/*.npz}\\
Figures~\ref{fig:kwave}, \ref{fig:vis}; \S\ref{sec:kwave}, measurements & \code{analyse\_kwave.py} & \code{exp15\_kwave\_summary.json}\\
Tables~\ref{tab:kwave}, \ref{tab:velocity}; \S\ref{sec:kwavevel} & \code{exp16\_velocity\_kwave.py} & \code{exp16\_velocity\_kwave\_*.json}\\
Table~\ref{tab:steep}, Figure~\ref{fig:steep} & \code{diag\_steep\_kwave.py} & \code{exp15\_steep\_diag.json}\\
\S\ref{sec:kwave}, source of the depth gradient & \code{focus\_compare\_kwave.py} & \code{exp15\_focus\_compare.json}\\
\bottomrule
\end{tabular}
\caption{Scripts and result files in the repository \code{NeedleTracking}.}
\label{tab:repro}
\end{table}

\subsection*{Acknowledgements}
The idea of this paper arose in discussions of the lane-tracking problem for
the Robotic Guide Dog project. The authors thank Cezary Zaboklicki for
discussions.

\bibliographystyle{amsplain}
\bibliography{refs}

\providecommand{\bysame}{\leavevmode\hbox to3em{\hrulefill}\thinspace}
\providecommand{\MR}{\relax\ifhmode\unskip\space\fi MR }
\providecommand{\MRhref}[2]{%
  \href{http://www.ams.org/mathscinet-getitem?mr=#1}{#2}
}
\providecommand{\href}[2]{#2}
\begin{thebibliography}{10}

\bibitem{beigi2021}
Parmida Beigi, Septimiu~E. Salcudean, Gary~C. Ng, and Robert Rohling,
  \emph{Enhancement of needle visualization and localization in ultrasound},
  Int. J. Comput. Assist. Radiol. Surg. \textbf{16} (2021), no.~1, 169--178.

\bibitem{grassmann_part1}
A.~M. Berman and S.~Dave, \emph{Grassmannian splatting {I}: Moving rank-2
  spacetime surfels for dynamic scene rendering}, Preprint (2026),
  arXiv:2607.10489.

\bibitem{gr24model}
A.~M. Berman, S.~Dave, and C.~Zaboklicki, \emph{The geometry and rendering of
  the $\mathrm{Gr}(2,4)$ moving-line primitive}, In preparation, 2026.

\bibitem{chin2008}
Ki~Jinn Chin, Anahi Perlas, Vincent W.~S. Chan, and Richard Brull, \emph{Needle
  visualization in ultrasound-guided regional anesthesia: challenges and
  solutions}, Reg. Anesth. Pain Med. \textbf{33} (2008), no.~6, 532--544.

\bibitem{graff24}
S.~Dave, \emph{A spacetime {G}aussian primitive is a point of a flag manifold:
  the geometry of the $\mathrm{Gr}(2,4)$ model}, In preparation, 2026.

\bibitem{fischler1981}
Martin~A. Fischler and Robert~C. Bolles, \emph{Random sample consensus: a
  paradigm for model fitting with applications to image analysis and automated
  cartography}, Commun. ACM \textbf{24} (1981), no.~6, 381--395.

\bibitem{montaldo2009}
Gabriel Montaldo, Micka{\"e}l Tanter, J{\'e}r{\'e}my Bercoff, Nicolas Benech,
  and Mathias Fink, \emph{Coherent plane-wave compounding for very high frame
  rate ultrasonography and transient elastography}, IEEE Trans. Ultrason.
  Ferroelectr. Freq. Control \textbf{56} (2009), no.~3, 489--506.

\bibitem{mwikirize2021}
Cosmas Mwikirize, Alvin~B. Kimbowa, Sylvia Imanirakiza, Andrew Katumba, John~L.
  Nosher, and Ilker Hacihaliloglu, \emph{Time-aware deep neural networks for
  needle tip localization in {2D} ultrasound}, Int. J. Comput. Assist. Radiol.
  Surg. \textbf{16} (2021), no.~5, 819--827.

\bibitem{mwikirize2018}
Cosmas Mwikirize, John~L. Nosher, and Ilker Hacihaliloglu, \emph{Convolution
  neural networks for real-time needle detection and localization in {2D}
  ultrasound}, Int. J. Comput. Assist. Radiol. Surg. \textbf{13} (2018), no.~5,
  647--657.

\bibitem{treeby2010}
Bradley~E. Treeby and Benjamin~T. Cox, \emph{k-{W}ave: {MATLAB} toolbox for the
  simulation and reconstruction of photoacoustic wave fields}, J. Biomed. Opt.
  \textbf{15} (2010), no.~2, 021314.

\bibitem{wagner1983}
Robert~F. Wagner, Stephen~W. Smith, John~M. Sandrik, and Hector Lopez,
  \emph{Statistics of speckle in ultrasound {B}-scans}, IEEE Trans. Sonics
  Ultrason. \textbf{30} (1983), no.~3, 156--163.

\bibitem{xia2017}
Wenfeng Xia, Simeon~J. West, Malcolm~C. Finlay, Jean-Martial Mari, Sebastien
  Ourselin, Anna~L. David, and Adrien~E. Desjardins, \emph{Looking beyond the
  imaging plane: {3D} needle tracking with a linear array ultrasound probe},
  Sci. Rep. \textbf{7} (2017), 3674.

\end{thebibliography}

\end{document}